\pdfoutput=1

\newcommand{\ifarxiv}[2]{#1}
\documentclass[letterpaper, 10pt, journal]{IEEEtran}

\usepackage[T1]{fontenc}

\usepackage{cite}
\usepackage{amsmath,amssymb,amsfonts,bm}
\usepackage{booktabs}
\usepackage{multirow}
\usepackage{array}
\usepackage{enumitem}
\usepackage{graphicx}
\usepackage{xcolor}
\usepackage{microtype}
\usepackage[hidelinks]{hyperref}

\providecommand{\ifarxiv}[2]{#2}

\hypersetup{
  pdftitle={Adapting Strong Receding-Horizon Quadruped Stair Policies: Action Selection, Dynamics Identification, Tracking Compensation, and Capability Retention},
  pdfauthor={Yumu Wang},
  pdfsubject={Quadruped Locomotion Adaptation},
  pdfkeywords={quadruped locomotion, receding-horizon action chunks, dynamics identification, tracking compensation, capability retention}
}

\newcommand{\R}{\mathbb{R}}
\newcommand{\pp}{\,\text{pp}}
\newcommand{\mrad}{\,\text{mrad}}
\newcommand{\mde}{\mathrm{MDE}_{80}}
\newcommand{\Lnomw}{\mathcal{L}_{\mathrm{nom}}^{\mathrm{weighted}}}
\newcommand{\Mhist}{\mathcal{M}_{\mathrm{hist}}}
\newcommand{\Mcred}{\mathcal{M}_{\mathrm{cred}}}

\newcommand{\Sown}{\Delta S_{\mathrm{own}}}
\newcommand{\Sret}{\Delta S_{\mathrm{ret}}}
\newcommand{\Tenv}{T_{1.5}}

\title{Adapting Strong Receding-Horizon Quadruped Stair Policies: Action Selection, Dynamics Identification, Tracking Compensation, and Capability Retention}

\author{%
Yumu Wang%
\thanks{Y.~Wang is with the College of Electronics and Information Engineering, Shenzhen University, Shenzhen, China (e-mail: \mbox{\texttt{caymanwang65@gmail.com}}).}
}

\begin{document}
\bstctlcite{IEEEexample:BSTcontrol}

\maketitle
\thispagestyle{plain}
\pagestyle{plain}

\setlength{\abovedisplayskip}{4.8pt plus 1.0pt minus 1.0pt}
\setlength{\belowdisplayskip}{4.8pt plus 1.0pt minus 1.0pt}

\begin{abstract}
Adapting a strong receding-horizon quadruped stair-climbing policy to out-of-distribution physical perturbations without eroding prior capability remains unresolved under strict survival contracts. Across more than $1.8$ million simulated rollouts on a twelve-degree-of-freedom quadruped over two disjoint cohorts (an eight-source unconditioned fixed-source cohort and a sixteen-source dynamics-conditioned cohort), we isolate four adaptation mechanisms on one $50\,$Hz execution-constrained control stack: pre-contact action selection, recursive online dynamics identification via a learned local affine response model, actuation-level joint tracking-error lead compensation, and low-rank weight plasticity with nominal anchoring. On prior source stairs, structured short-horizon replanning lifts unseen completion from $59.38\%$ to $89.94\%$ ($+30.57\pp$), whereas $36{,}792$ counterfactual branches show causal pre-contact selection fails across unseen geometries ($-0.98\pp$), and a twenty-four-episode nominal-anchored sidecar confines mean retention changes to $-1.39$ to $-0.51\pp$ without establishing target gains. In the sixteen-source cohort, confirmatory stationary endpoints remain modest or near zero ($P1 = +3.59\pp$, $97.5\%$ CI $[-3.54, +10.45]$; $P2 = +0.05\pp$, $97.5\%$ CI $[-1.65, +1.75]$), while recursive random-walk filtering lowers abrupt switching error by $19.7\%$ to $70.2\%$ vs.\ cumulative filtering beneath a bounded frozen response surface. Under $0.70\times$ proportional-gain degradation, all six online RL arms stall at $0.00\%$ through $200$ episodes, whereas known-gain tracking-error lead reaches $90.33\%$ (pre-guard residual hook) and $95.41\%$ (post-guard actuation). Finally, strengthening the joint nominal anchor restores $200$-episode nominal retention from $88.31\%$ to $98.00\%$ ($+9.69\pp$) while reducing target completion from $13.40\%$ to $6.93\%$ ($-6.47\pp$).
\end{abstract}


\section{Introduction}
\label{sec:intro}

\IEEEPARstart{L}{egged} robots trained with massively parallel reinforcement learning (RL) and perceptive terrain encoders now traverse rugged stairs and unstructured outdoor steps reliably in simulation and hardware~\cite{lee2020learning,miki2022learning,rudin2022learning,grandia2023perceptive,gangapurwala2022rloc,jenelten2024dtc}. Once such a policy already climbs unseen staircases reliably under nominal dynamics, deploying it into an altered physical regime (carrying an off-center payload, climbing low-friction icy risers, transitioning abruptly between loaded and unloaded regimes, or suffering partial actuator gain degradation) poses a markedly different engineering problem from learning locomotion from scratch. Under a strong baseline policy, adaptation must deliver measurable closed-loop gains on the shifted domain without triggering catastrophic forgetting of nominal stair capability or violating joint-level safety guardrails.

Most existing adaptation pipelines focus on a single lever in isolation: selecting among candidate trajectories before contact, inferring latent physical parameters from proprioceptive history~\cite{kumar2021rma,fu2022roa,long2024himloco,liu2025locoformer,queeney2025gram}, injecting model-based or analytical disturbance compensation~\cite{lyu2026adapt,kim2025friction,haack2025mass}, or updating policy weights online via reinforcement learning~\cite{kostrikov2023demonstrating,bohlinger2025gait,levy2024ssrl,hu2025rtr,li2026rapid,as2026what}. Because these mechanisms are rarely evaluated side by side on the same robot, control interface, and completion referee, three foundational questions remain open:
\begin{enumerate}[leftmargin=*,itemsep=2pt]
\item \emph{Where do pre-contact selection and dynamics identification saturate?} When a strong baseline already negotiates most stairs, can test-time candidate selection or multi-episode dynamics estimation close severe distribution shifts, or are their gains bounded by the frozen control surface?
\item \emph{When does weight-level plasticity lose to actuation-level feedback?} Under severe actuator weakness or combined payload-and-friction shifts, can few-shot or $200$-episode online RL discover stabilizing compensations, or do physical control bottlenecks require direct joint-space tracking compensation?
\item \emph{What is the quantitative cost of preserving nominal skill during online fine-tuning?} When online updates modify a shared policy backbone over hundreds of episodes, can credit assignment and nominal anchoring recover nominal capability without suppressing target-domain adaptation?
\end{enumerate}

\subsection{Scope Boundary Relative to Prior Execution-Interface Work}
\label{sec:boundary}

This study builds upon execution-constrained action-chunk interfaces for legged robots while maintaining a strict evidentiary boundary relative to \ifarxiv{companion work~\cite{wang2026execution}}{prior work by Wang~\cite{wang2026execution}}. Wang~\cite{wang2026execution} examined multi-rate execution fidelity across nonlinear model-predictive control and whole-body quadratic-programming stacks versus neural action-chunk policies, establishing generation-zero execution equivalence and first-unfreeze mechanics on a fixed Gen.~1 pool. The present manuscript does not claim the initial formulation of execution-constrained action chunks or causal box-and-slew projection; instead, it conducts a dedicated, newly executed investigation on the MuJoCo-Warp platform~\cite{todorov2012mujoco} under a distinct $20.0\,$s top-platform support-latch and fault-free survival contract, studying what happens \emph{after} a strong receding-horizon stair policy is already in hand across more than $1.8$ million simulated rollouts. None of the experimental data, controller comparisons, or benchmark suites from~\cite{wang2026execution} are reused here.

\subsection{Summary of Empirical Architecture and Contributions}

We organize our investigation around two strictly disjoint experimental cohorts sharing the same $50\,$Hz residual action-chunk interface ($C = 5$ proposed slots, $E = 2$ executed slots) on a $200\,$Hz twelve-degree-of-freedom quadruped plant. \textbf{Cohort~A} trains eight independent unconditioned fixed-source stair policies across two prior stair families (\texttt{Offset} carrying a left-offset $+2.0\,$kg torso payload and unloaded \texttt{Transition}) and examines short-horizon replanning versus direct five-slot handover, pre-contact counterfactual action selection across $36{,}792$ branched trajectories, and twenty-four-episode protected online updating with causal history and survival-aligned credit assignment. \textbf{Cohort~B} trains sixteen independent dynamics-conditioned stair policies across $1{,}532{,}160$ closed-loop episodes spanning five geometry-disjoint splits ($661{,}504$ query, counterfactual, and pre-contact \texttt{M3} rollouts on $64$ query geometries; $75{,}776$ nominal-retention rollouts on $64$ nominal geometries; $585{,}472$ online support rollouts on $32$ support geometries; $208{,}896$ development-selection rollouts on $32$ development geometries; and $512$ nominal replay-bank rollouts, plus $3{,}072$ preliminary stress-test rollouts), using a $64 \times 2$ sign-balanced entrance roster per single-domain query evaluation ($2{,}048$ rollouts/arm across $16$ sources; $1{,}024$ across matched first $8$ sources), dissecting stationary and non-stationary four-dimensional physical identification, frozen response-surface limits, actuation-level weak-motor lead compensation, and $200$-episode low-rank online adaptation. All confidence intervals use paired cluster bootstrap resampling across training sources and held-out stair geometries~\cite{agarwal2021rliable}, separating prespecified confirmatory endpoints from exploratory mechanistic contrasts.

Taken together, the two cohorts establish four empirical findings that govern practical adaptation of strong legged policies:
\begin{itemize}[leftmargin=*,itemsep=2pt]
\item \textbf{Pre-contact action selection is continuation-dependent and does not transfer causally across unseen geometries:} Structured short-horizon replanning raises unseen stair completion from $59.38\%$ to $89.94\%$ ($+30.57\pp$), and bounded five-slot direct handover separates an early validation drop ($-14.45\pp$) from late bounded recovery ($+30.96\pp$). Yet even though post-contact same-layout selection unlocks $+19.34$ to $+20.12\pp$, cross-layout generalization drops to $+4.13$ to $+6.20\pp$ (with $+6.81\pp$ continuation dependence), and leave-one-geometry-out causal pre-action selection yields $-0.98\pp$ ($[-4.88, +3.13]$).
\item \textbf{Dynamics identification tracks non-stationary physical shifts rapidly, but frozen conditioning saturates below severe shifts:} A learned local affine response model coupled with an eigendecomposed random-walk covariance filter ($q^* = 0.0001$) cuts four-dimensional latent estimation error relative to cumulative filtering at all sixteen non-stationary switching milestones (by $19.7\%$--$70.2\%$, including $70.2\%$ on unloading and $52.7\%$ on reloading) with zero numerical solve failures. However, stationary sixteen-source confirmatory endpoints remain modest or near zero ($P1 = +3.59\pp$, $97.5\%$ CI $[-3.54, +10.45]$; $P2 = +0.05\pp$, $97.5\%$ CI $[-1.65, +1.75]$), frozen oracle conditioning reaches only $14.43\%$ on extreme shifts, and on low-friction terrain zero-latent execution attains higher point completion than oracle conditioning ($+3.42\pp$ on \texttt{B\_ood} via lower post-support absorption $\Delta U = -2.34\pp$, and $+4.30\pp$ on \texttt{B\_stair\_ice} via higher top-platform support $\Delta H = +5.57\pp$ outweighing $\Delta U = +1.27\pp$, with both $95\%$ CIs spanning zero).
\item \textbf{Actuation-level tracking feedback solves actuator gain degradation where online RL stalls:} Under a $0.70\times$ joint proportional-gain drop, both frozen conditioning and all six online RL arms remain at $0.00\%$ strict completion through $200$ episodes ($0/1{,}024$ query rollouts even under a $45$-point static latent grid search). By contrast, given the known gain factor and joint tracking-error feedback, actuation-level lead compensation jumps immediately to $90.33\%$ via pre-guard residual-hook lead and $95.41\%$ via post-guard actuation lead, demonstrating that structural control-loop defects cannot be compensated by latent conditioning or reward-driven weight updates alone.
\item \textbf{Online weight plasticity exhibits a hard plasticity--retention trade-off on a shared backbone:} Across both cohorts, unprotected online fine-tuning severely erodes nominal stair skill ($-7.08$ to $-27.59\pp$ in Cohort~A; $-10.79\pp$ in Cohort~B at $n = 200$). In Cohort~A, freezing the actor trunk with a nominal-anchored sidecar confines mean retention changes to $-1.39$ to $-0.51\pp$ at $n = 24$ but yields near-null target increments at $n = 12$ ($\Mhist = +0.44\pp$, $\Mcred = -1.61\pp$). In Cohort~B, a three-step $200$-episode low-rank ablation shows that retaining all $1{,}181$ single-slot absorbing blocks does not eliminate nominal forgetting, whereas strengthening the joint zero-bias nominal anchor recovers nominal retention to $98.00\%$ ($+9.69\pp$, $[+6.62, +12.79]$) at the direct expense of cutting target-domain completion from $13.40\%$ to $6.93\%$ ($-6.47\pp$, $[-11.21, -2.08]$).
\end{itemize}

\subsection{Related Work}
\label{sec:related}

\begin{figure*}[t]
\centering
\includegraphics[width=\textwidth]{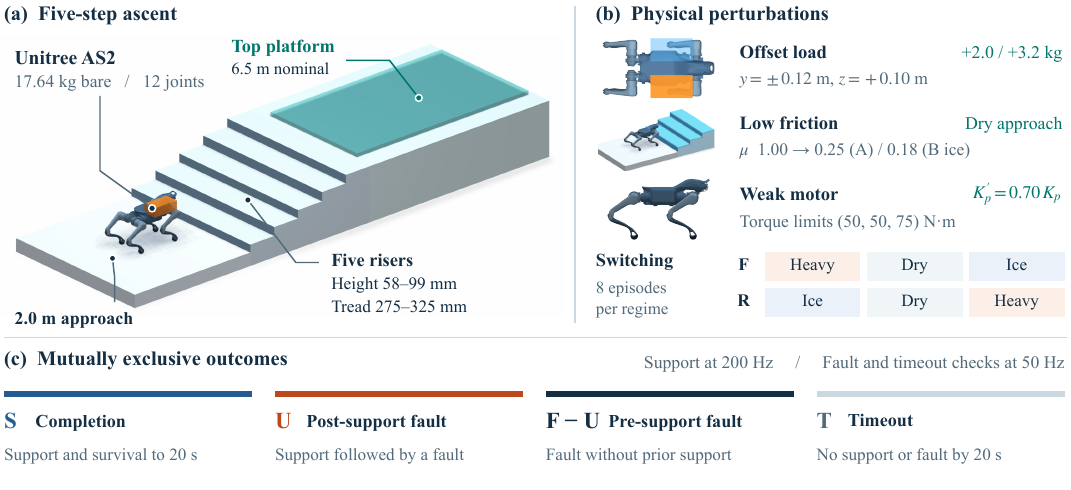}
\caption{Five-step simulation benchmark. (a) Riser heights span all tasks. (b) Loads use one offset at a time. Cohort~B ice begins at the stairs. Reduced gain affects all joints. (c) Support $H$ latches at a physics substep. A fault can follow in the same slot. Strict completion $S=H-U$ requires support at least once and survival to the 20~s deadline. Colors match Fig.~\ref{fig:cohort_a_source}(a).}
\label{fig:benchmark}
\end{figure*}

\textbf{Receding-Horizon Residual Policies and Action Chunking:} Temporal abstraction~\cite{sutton1999between} and multi-step action chunking have transformed visuomotor manipulation~\cite{zhao2023learning,chi2023diffusion} and off-policy RL~\cite{li2025qchunking,li2026dqc} by reducing compounding single-step errors and stabilizing temporal-difference bootstrapping. Residual policy learning overlays bounded corrections onto an existing base controller~\cite{silver2018residual,johannink2019residual,ankile2025resfit,xiao2026pld}, while hybrid optimal-control and RL architectures pair model-predictive footholds with neural tracking~\cite{grandia2023perceptive,gangapurwala2022rloc,jenelten2024dtc}. Recent offline-to-online and experience-driven robotics frameworks (including twin delayed critics~\cite{fujimoto2018addressing}, advantage-weighted updates~\cite{peng2019awr,nair2020awac}, implicit and calibrated Q-learning~\cite{kostrikov2022iql,nakamoto2023calql}, batch-normalized critics~\cite{bhatt2024crossq}, warm-start and unified online fine-tuning~\cite{lei2024unio4,zhou2025wsrl,luo2024hilserl,amin2025recap}, and tokenized RL adaptation~\cite{xu2026rlt,lu2026arise}) show how sensitive online improvement is to critic calibration, actor parameterization, and exploration noise. Our Cohort~A analysis isolates how bounded five-slot direct handover and two-slot receding-horizon residual chunks behave once the baseline policy is already highly capable.

\textbf{Dynamics Conditioning and Online System Identification:} A major lineage in legged locomotion infers latent environment vectors from proprioceptive history via teacher--student distillation or regularized online adaptation~\cite{kumar2021rma,fu2022roa,long2024himloco,queeney2025gram}, long-context transformers~\cite{liu2025locoformer}, analytical disturbance-aware training~\cite{lyu2026adapt}, or explicit online estimation of payload mass and ground friction~\cite{kim2025friction,haack2025mass}. While these works demonstrate strong in-distribution and moderate out-of-distribution generalization, fewer studies decouple estimation accuracy from closed-loop control capability under severe distribution shifts and abrupt bidirectional regime switching. Our Cohort~B protocol directly separates latent identification error, finite response-surface capacity, and actuation-level tracking feedback under matched source policies.

\textbf{On-Robot Online RL and Capability Retention:} Sample-efficient on-robot locomotion learning has achieved walking from scratch in minutes using off-policy RL or semi-structured dynamics models~\cite{kostrikov2023demonstrating,bohlinger2025gait,levy2024ssrl,as2026what}, while recent humanoid and quadruped pipelines adapt pretrained policies to new dynamics or embodiments using low-rank adapters~\cite{hu2022lora} and targeted online fine-tuning~\cite{hu2025rtr,li2026rapid}. Continual learning theory has long documented catastrophic forgetting and loss of plasticity across elastic weight consolidation, replay buffers, progressive columns, and continual backpropagation~\cite{kirkpatrick2017ewc,rolnick2019clear,rusu2016progressive,dohare2024plasticity}. What remains scarce in legged robotics is a paired, statistically powered quantification of both target adaptation and reset-context nominal retention on strict survival contracts across protected sidecars and anchored low-rank adapters; Sections~\ref{sec:precontact_short} and~\ref{sec:lead_plasticity} provide that measurement.

\section{Physical Benchmark, Control Stack, and Disjoint Experimental Cohorts}
\label{sec:platform}

All experiments run on the same $200\,$Hz MuJoCo-Warp~\cite{todorov2012mujoco} simulation of a twelve-degree-of-freedom quadruped (Unitree AS2 geometry and mass distribution) climbing five-step staircases onto an elevated $6.5\,$m top platform, controlled through a shared $50\,$Hz execution-constrained neural interface. Fig.~\ref{fig:benchmark} renders the physical task geometry and the four shift mechanisms studied across our two cohorts, and Fig.~\ref{fig:architecture} summarizes the control stack and the four adaptation entry points evaluated in Sections~\ref{sec:precontact_short}--\ref{sec:lead_plasticity}. Fig.~\ref{fig:app_archive} shows archived examples of the residual and Direct controllers under their respective test conditions.

\subsection{Plant Dynamics, Stair Geometry, and Strict Completion Referee}
\label{sec:plant_contract}

The simulator integrates rigid-body dynamics at $200\,$Hz ($\Delta t_{\mathrm{sim}} = 0.005\,$s) with four physics substeps per $50\,$Hz control slot ($\Delta t = 0.02\,$s). Each leg comprises hip abduction/adduction, thigh pitch, and knee pitch actuators driven by joint proportional--derivative (PD) servo loops with nominal stiffness $K_p = (40, 40, 60)\,\mathrm{N{\cdot}m/rad}$, damping $K_d = (2, 2, 3)\,\mathrm{N{\cdot}m{\cdot}s/rad}$, torque limits $\tau_{\max} = (50, 50, 75)\,\mathrm{N{\cdot}m}$, joint velocity limits $(24, 24, 16)\,\mathrm{rad/s}$, and rotor armatures $(0.026, 0.026, 0.038)\,\mathrm{kg{\cdot}m^2}$ per leg. Unless specified otherwise, a frozen $50\,$Hz perceptive base controller $q_{\mathrm{base},t} \in \R^{12}$ tracks a constant forward velocity command $c_{xy} = (0.35, 0.0)\,\mathrm{m/s}$ ($c_z = 0$) from a $234$-dimensional proprioceptive and yaw-aligned $17 \times 11$ height-scan observation.

\begin{figure*}[t]
\centering
\includegraphics[width=\textwidth]{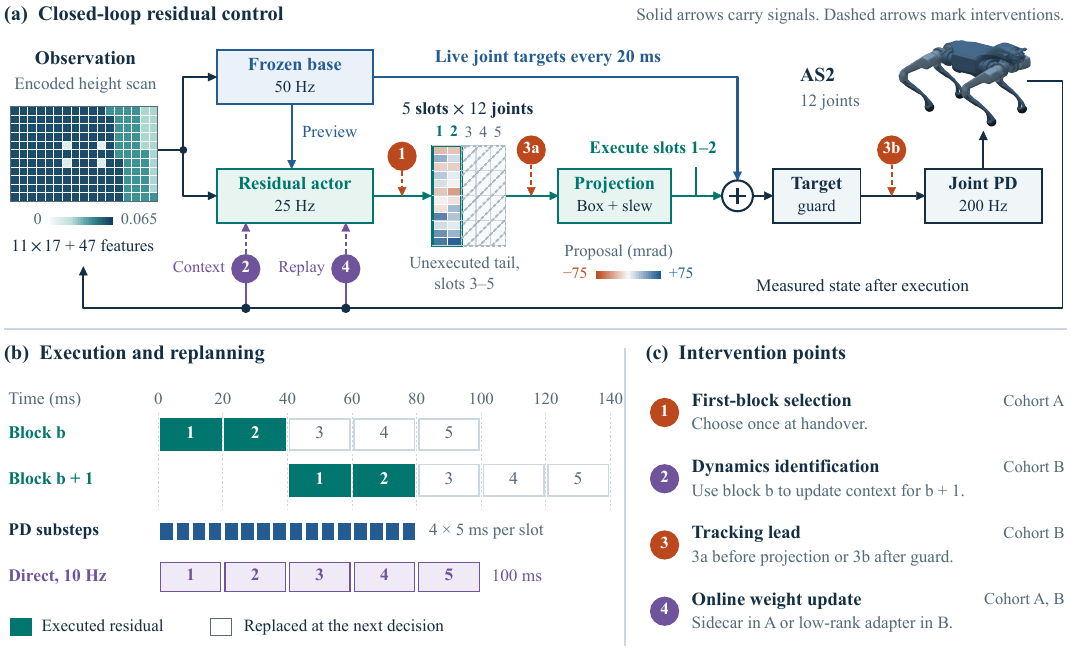}
\caption{Multirate residual control. (a) Struct-AWR probe at 2.12~s. Scan columns point forward and rows to the left. In this deterministic mean sample, unexecuted slots 3--5 carry zero proposals. The policy projects five slots. The plant reprojects slots 1--2 for execution with the live base. T2 projects only that pair. (b) The residual replans every 40~ms. Direct commits five targets for 100~ms without live base addition. (c) Hooks 3a and 3b are alternatives.}
\label{fig:architecture}
\end{figure*}

Every staircase begins with a $2.0\,$m flat approach ($x \in [0.0, 2.0]\,$m, width $y \in [-1.6, 1.6]\,$m; robot spawn $x \in [1.08, 1.37]\,$m), followed by five steps with independently sampled per-step tread depth in $[0.275, 0.325]\,$m and riser height in $[62, 80]\,$mm (\texttt{Offset} stairs), $[76, 99]\,$mm (\texttt{Transition} stairs and Cohort~B shift suites), or $[58, 99]\,$mm (Cohort~B source prior), terminating in an elevated top platform extending to $x = 10.0\,$m ($6.375$--$6.625\,$m length, nominal $6.5\,$m). Each episode lasts $20.0\,$s ($1{,}000$ control slots) and is evaluated by a deterministic dual-rate referee---sampling and latching top-platform support $H$ at the $200\,$Hz ($5\,$ms) physics substep while adjudicating absorbing termination $F$ and timeout $T$ at each $50\,$Hz ($20\,$ms) control-slot end---that decomposes every rollout into mutually exclusive outcomes:
\begin{equation}
S = H - U, \qquad S + F + T = 1,
\label{eq:def_S}
\end{equation}
where $H \in \{0, 1\}$ (top-platform support latch) latches irreversibly to $1$ once any foot contacts the top-platform surface with world-$z$ contact-normal cosine $\ge 0.99$, positive local normal force, and upward vertical force $F_z > 0$ while the pre-step root reference $(x, y)$ lies inside the top-platform horizontal bounds and strictly above the landing surface ($z_{\mathrm{root}} > z_{\mathrm{plat}}$) prior to any absorbing fault; $F \in \{0, 1\}$ denotes physical absorbing termination, triggered at control-slot end by torso tilt ($\mathrm{up}_z < 0.35$), torso or thigh non-foot contact above $1\,$N force norm (isolated calf contact incurs only a $-0.05/\text{slot}$ training penalty without termination), joint position margin $< -0.02\,$rad, or joint velocity margin $< -0.5\,$rad/s; $U = H \land F$ (post-support absorption) indicates latching $H$ and subsequently triggering any physical absorbing fault before the $20.0\,$s horizon ends (including a final control slot where substep support latches before a slot-end absorbing fault, recording $H = 1, U = 1, S = 0$); and $T = \neg H \land \neg F$ denotes surviving $20.0\,$s without ever latching top-platform support. Thus $S = H - U$ (strict top-platform completion) requires latching top-platform support at least once and surviving the full $20.0\,$s episode without absorbing failure, without enforcing continuous four-foot stationarity or final-slot platform occupancy (across $16{,}512$ Cohort~A source evaluation rollouts---$8{,}192$ validation plus $8{,}320$ blind holdout---$81$ episodes [$69$ validation, $12$ holdout] achieve $S = 1$ without ending on the platform, and scoring the stricter post-hoc composite criterion $S \land \texttt{end\_on\_platform}$ on blind holdout yields $920/1{,}024 = 89.84\%$ vs.\ $69/128 = 53.91\%$, $+35.94\pp$, for \texttt{Struct-AWR} over \texttt{Frozen-Base}). Separating $H$ and $U$ is essential because several adaptation failures lose completion not by failing to climb ($H$), but by inducing elevated post-support absorption ($U$).

\subsection{Dual Control Input Paths, Causal Projection, and Return Formulation}
\label{sec:control_paths}

Our experiments compare two distinct control input paths over five-slot ($100\,$ms) action chunks on the same plant:
\begin{enumerate}[leftmargin=*,itemsep=2pt]
\item \textbf{Receding-Horizon Residual Path ($C = 5, E = 2$):} At every $25\,$Hz ($40\,$ms) decision block $b$, a structured policy receives $o_t$, the previous accepted pre-guard residual ($12\,$D), and a five-slot preview ($5 \times 14\,$D) holding the current base request constant paired with $2\,$D forward gait-phase features. It outputs a five-slot residual chunk $u_{b,0:4} \in \R^{5 \times 12}$ overlaid on the live $50\,$Hz base target $q_{\mathrm{base},t}$. The residual actor head squashes raw outputs with $\tanh$ scaled by $\bm{\rho} = (120, 300, 300)\mrad$ (hip, thigh, knee), after which sequential projection (\texttt{JointResidual60D.project}) enforces the amplitude box $\pm\bm{\rho}$ and per-slot slew bound $\bm{\Delta}_{\max} = (60, 150, 150)\mrad/\text{slot}$ relative to the preceding accepted pre-guard residual via hard clamping. During execution, the plant reprojects and executes only the first $E = 2$ slots ($j \in \{0, 1\}$) against the live $50\,$Hz base request $q_{\mathrm{base},t}$, with no backward influence from the unexecuted tail ($j \in \{2, 3, 4\}$).
\item \textbf{Direct Five-Slot Handover Path ($C = 5, E = 5$, Cohort~A):} To isolate why residual receding-horizon parameterization works, we also evaluate a five-slot open-loop direct handover policy ($10\,$Hz replanning) conditioned on $o_t$, the previous guarded rest-relative target, and a frozen five-slot predictor preview (slot~$0$ equals the current rest-relative base request and slots~$1$--$4$ add frozen-network predicted offsets, paired with $2\,$D gait-phase features). Policies output rest-relative joint targets over all five slots without a separate residual slew layer; inside the skip-connected direct parameterization, $\bm{\rho} \odot \tanh(f_\theta / \bm{\rho})$ bounds only the learned correction relative to the visible reference preview, whereas removing the skip connection yields pure behavior-cloned direct prediction (\texttt{NoSkip-BC}).
\end{enumerate}
Before PD torque computation, final joint targets on both paths pass through a shared outer plant-level target safety guard: a lookahead joint-limit damper checking $q + \dot{q}(\Delta t + K_d / K_p)$ (clamping inward proposals toward $q$ when approaching limits) followed by the intersection of static joint limits $[q_{\min}, q_{\max}]$, instantaneous PD torque feasibility $[q + (K_d / K_p)\dot{q} \pm \tau_{\max} / K_p]$, and per-slot target step bounds (holding the previous safe target if the intersection is empty or non-finite).

\begin{table*}[t]
\centering
\caption{Training populations, control interfaces and evaluation units}
\label{tab:cohorts}
\fontsize{8.25pt}{9.55pt}\selectfont
\setlength{\tabcolsep}{2.6pt}\renewcommand{\arraystretch}{1.02}
\begin{tabular*}{\linewidth}{@{\extracolsep{\fill}}>{\raggedright\arraybackslash}p{0.131\linewidth}>{\raggedright\arraybackslash}p{0.39\linewidth}>{\raggedright\arraybackslash}p{0.424\linewidth}@{}}
\toprule
Design & \textbf{A\quad Fixed-source residual policies} & \textbf{B\quad Dynamics-conditioned policies} \\
\midrule
Sources & 8 policies ($s_{10}$--$s_{17}$) in two strata of four. & 16 policies ($s_{10}$--$s_{25}$). Matched ablations use the first eight. \\
\addlinespace[2.1pt]
Training prior & Offset, 62--80\,mm risers with a 2.0\,kg left load. Transition, 76--99\,mm risers without added load. & Independent load and friction marginals on 58--99\,mm risers. The exact origin has 12.25\% probability. \\
\addlinespace[2.1pt]
Control & 25\,Hz residual on 50\,Hz base, or 10\,Hz five-slot Direct. & 25\,Hz residual on 50\,Hz base, four inputs via $\Tenv(z)$. \\
\addlinespace[2.1pt]
Test roster & Autonomous, 128 base or 1,024 per arm. Handover, 512 target and 1,024 prior cells after repeat averaging. & 64 geometries $\times$ 2 entrances (2,048 trials for 16 sources, 1,024 for 8). Support and development use 32 geometries. \\
\addlinespace[2.1pt]
Shifts & Right load of 2.0\,kg or unloaded low friction ($\mu=0.25$) on 76--99\,mm risers. & Nominal (I), offset load or low friction (II), heavy load, ice, weak motors or compound shift (III), and two switch orders. \\
\addlinespace[2.1pt]
Adaptation & First-block selection and 24-episode updates. Handover $S$ at 0.40\,m ($n=0$) was 88.84\% prior, 57.42\% pooled target (77.05\% low friction, 37.79\% offset load). & Identification, 24-episode switching, tracking lead and 200-episode adaptation. \\
\midrule
Total rollouts & $>368{,}640$ evaluations and branches, including 36,792 branches, 81,920 ladder and 81,920 sidecar trials. & 1,532,160 (661,504 query, counterfactual or M3, 75,776 nominal, 585,472 support, 208,896 development and 512 replay) plus 3,072 stress tests. Together, A and B exceed 1.90 million. \\
\bottomrule
\end{tabular*}
\end{table*}

All critics share the same per-slot $50\,$Hz exponential discount $\gamma_{\mathrm{slot}} = e^{-0.002} \approx 0.998002$ while matching their multi-step return horizon $m$ to each study's decision cadence: five two-slot blocks ($m \le 10$ valid slots, $0.20\,$s, \texttt{TD5}) in Cohort~A/B source training and Cohort~A protected sidecars; eight two-slot blocks ($m \le 16$ slots, $0.32\,$s) in Cohort~A \texttt{HighLR-CoherentTD8}; one five-slot block ($m \le 5$ slots, $0.10\,$s) in Cohort~A \texttt{Direct}; and one two-slot block ($m \le 2$ valid slots, $0.04\,$s, one-block TD) in Cohort~B $200$-episode \texttt{T2} online adaptation. For an episode executing $m$ valid slots from block $b$, the elapsed-slot Bellman target is
\begin{equation}
y_b = \sum_{k=0}^{m-1} \gamma_{\mathrm{slot}}^{k}\, r_{t_b + k} + \mathbf{1}_{\mathrm{boot}}\, \gamma_{\mathrm{slot}}^{m}\, \min_{i \in \{1,2\}} Q_{\bar{\phi}_i}\!\left(s_{b'}, a_{b'}\right),
\label{eq:bellman_target}
\end{equation}
where $\mathbf{1}_{\mathrm{boot}} = 0$ on absorbing failures and $\mathbf{1}_{\mathrm{boot}} = 1$ on normal transitions (modified selectively under survival-aligned credit assignment in Section~\ref{sec:precontact_short}). At each $50\,$Hz slot $t$, the base training reward combines velocity tracking, posture, torque efficiency, calf-contact penalty, forward/vertical progress, and absorbing failure penalty:
\begin{equation}
r_t = 0.02\,(D_t - 2.5\,I_{\mathrm{calf}}) + 2\Delta x_t + \Delta z_t - 5 F_t,
\label{eq:base_reward_short}
\end{equation}
where $D_t$ is the dense locomotion quality term (detailed verbatim in Appendix~\ref{app:cohort_a}), $I_{\mathrm{calf}} \in \{0, 1\}$ marks above-threshold calf contact, $\Delta x_t$ and $\Delta z_t$ are signed world-frame root displacements, and $F_t \in \{0, 1\}$ marks absorbing termination.

\subsection{Disjoint Dual-Cohort Design and Statistical Discipline}
\label{sec:cohorts}

A central methodological safeguard of this manuscript is strict denominator separation between our two cohorts (Table~\ref{tab:cohorts}). \textbf{Cohort~A} trains $8$ independent unconditioned fixed-source residual policies (sources $s_{10}$--$s_{17}$) across two prior stair families without explicit dynamics conditioning. Source \texttt{Offset} stairs ($62$--$80\,$mm risers) carry an added $+2.0\,$kg rigid torso payload offset to the \emph{left} side at $(+0.05, +0.12, +0.10)\,$m in the base frame (updating total mass from $17.64$ to $19.64\,$kg, center of mass, and inertia tensor), whereas source \texttt{Transition} stairs ($76$--$99\,$mm risers) use the unloaded nominal configuration ($17.64\,$kg). For twenty-four-episode online adaptation, Target Domain~A (\texttt{Eccentric-Load}) laterally \emph{reverses} the $+2.0\,$kg payload to the right side $(+0.05, -0.12, +0.10)\,$m on taller $76$--$99\,$mm risers, while Target Domain~B (\texttt{Low-Friction}) keeps the unloaded $17.64\,$kg mass on $76$--$99\,$mm risers with sliding friction reduced to $0.25$. Within Cohort~A, two evaluation protocols remain strictly separate: an \textbf{autonomous \texttt{tick = 0} protocol} in Section~\ref{sec:cohort_a_source} where residual policies act from episode start ($8 \times 2 \times 64 = 1{,}024$ unseen holdout rollouts per learned arm; $128$ for shared \texttt{Frozen-Base}), and a \textbf{pre-riser handover online protocol} in Section~\ref{sec:precontact_short} where \texttt{Frozen-Base} guides the flat approach until ground-truth first-riser distance satisfies $d_{\mathrm{GT}} \le 0.40\,$m before handing over to the residual policy (see the zero-episode reference in Fig.~\ref{fig:cohort_a_plane}(b)).

\begin{figure*}[t]
\centering
\includegraphics[width=\textwidth]{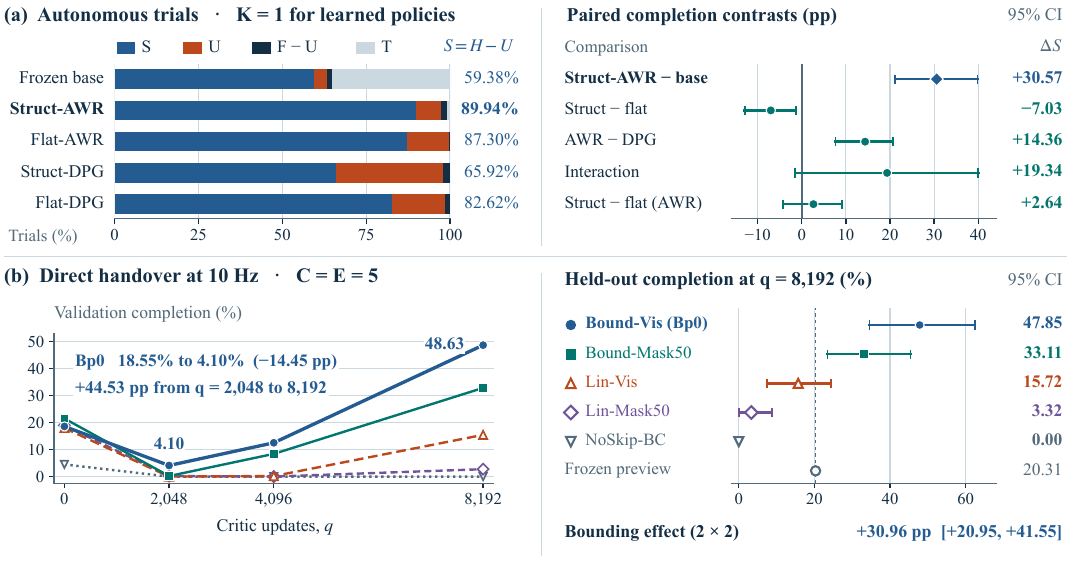}
\caption{Cohort~A source policies and direct handover. (a) Autonomous evaluation uses $128$ held-out trials for the frozen $50\,$Hz base and $1{,}024$ per learned arm with $25\,$Hz residual replanning. The four outcomes partition all trials. The complete Struct-AWR recipe and the structural main effect are separate contrasts. (b) Direct policies execute all five slots before replanning. Bound-Vis (Bp0) rises $44.53\pp$ from its validation low to the last checkpoint. The $+30.96\pp$ bounding effect compares bounded and linear policies across both masking conditions on held-out stairs. The dashed vertical line marks the frozen preview. Whiskers give $95\%$ intervals, paired for the contrasts.}
\label{fig:cohort_a_source}
\end{figure*}

\textbf{Cohort~B} trains $16$ independent dynamics-conditioned policies (sources $s_{10}$--$s_{25}$) over an explicit four-dimensional physical prior and logs $1{,}532{,}160$ closed-loop rollouts across five geometry-disjoint splits ($661{,}504$ query, counterfactual, and \texttt{M3} rollouts on $64$ query geometries; $75{,}776$ nominal-retention rollouts on $64$ nominal geometries; $585{,}472$ online support rollouts on $32$ support geometries; $208{,}896$ development-selection rollouts on $32$ development geometries; and $512$ nominal replay-bank rollouts, plus $3{,}072$ preliminary stress-test rollouts). Each single-domain query evaluation uses a fixed $64$-geometry $\times 2$ sign-balanced-entrance roster (opposite lateral-offset and yaw signs with independently sampled magnitudes; $128$ cells per source per domain; $2{,}048$ rollouts/arm across $16$ sources or $1{,}024$ across the matched first $8$ sources). The Cohort~B suites cover \texttt{Suite~I} (in-prior), \texttt{Suite~II} (moderate out-of-distribution: \texttt{A\_ood}, \texttt{B\_ood}), \texttt{Suite~III} (severe shifts: \texttt{A\_heavy32}, \texttt{B\_stair\_ice}, \texttt{K\_weak\_motor}, \texttt{AB\_compound}), and bidirectional non-stationary switching trajectories (\texttt{F} and \texttt{R}). Because the two cohorts differ in training-source distributions, stair rosters, and shift magnitudes, \textbf{we never pool metrics across cohorts or connect Cohort~A and Cohort~B points on a shared curve}. Every causal effect is estimated strictly within its own cohort: the shared $50\,$Hz execution stack renders failure modes physically comparable across cohorts without ranking Cohort~A's $24$-episode regime against Cohort~B's $200$-episode regime across distinct training priors and test conditions. Within each cohort, every treatment--control comparison uses paired two-way cluster bootstrap resampling ($B = 10{,}000$ draws over sources and held-out geometries simultaneously)~\cite{agarwal2021rliable}, reserving Bonferroni-adjusted $97.5\%$ intervals for the two prespecified sixteen-source confirmatory endpoints ($P1$ and $P2$) in Cohort~B.

\subsection{Cohort A Strong-Source Transition and Direct Handover Temporal Separation}
\label{sec:cohort_a_source}

Before testing adaptation mechanisms, we establish how the strong Cohort~A source policy is formed and why short-horizon residual replanning outperforms direct five-slot action handover. On the held-out unseen prior source stair roster under autonomous \texttt{tick = 0} evaluation ($N = 1{,}024$ rollouts per learned arm across eight sources; $64$ \texttt{Offset} and $64$ \texttt{Transition} entries per source), the frozen $50\,$Hz base policy achieves $59.38\%$ strict completion ($H = 63.28\%$, $U = 3.91\%$, $76/128$ shared geometries). Training the complete structured leg-factored residual policy with offline-to-online advantage-weighted regression (\texttt{Struct-AWR}, $K = 1$ deterministic execution) elevates unseen strict completion to $89.94\%$ ($921/1{,}024$; $H = 97.17\%$, $U = 7.23\%$), a paired full-recipe gain of $+30.57\pp$ ($95\%$ CI $[+21.19, +39.84]$; Fig.~\ref{fig:cohort_a_source}(a)).

We further decompose the learned $2 \times 2$ source factorial crossing policy architecture (\texttt{Struct} vs.\ \texttt{Flat}) and actor updater (\texttt{Candidate-AWR} vs.\ deterministic policy gradient \texttt{DPG}): strict completion reaches $89.94\%$ for \texttt{Struct-AWR}, $87.30\%$ ($894/1{,}024$) for \texttt{Flat-AWR}, $82.62\%$ ($846/1{,}024$) for \texttt{Flat-DPG}, and $65.92\%$ ($675/1{,}024$) for \texttt{Struct-DPG}. Across these four cells, the updater contrast (\texttt{Candidate-AWR} $-$ \texttt{DPG}) averages $+14.36\pp$ ($95\%$ CI $[+7.62, +20.65]$), while the architecture contrast (\texttt{Struct} $-$ \texttt{Flat}) averages $-7.03\pp$ ($95\%$ CI $[-12.94, -1.32]$). That negative architecture main effect reflects \texttt{Struct-DPG} trailing \texttt{Flat-DPG} by $-16.70\pp$ ($[-32.32, -1.46]$), as \texttt{Struct-DPG} reaches the top platform at $H = 97.85\%$ yet loses $U = 31.93\%$ to post-support absorption. Constraining updates with \texttt{Candidate-AWR} suppresses post-support absorption down to $U = 7.23\%$ on \texttt{Struct-AWR} ($88.48\%$ \texttt{Offset}, $91.41\%$ \texttt{Transition}), but neither the full architecture $\times$ updater interaction ($+19.34\pp$, $95\%$ CI $[-1.56, +40.04]$) nor \texttt{Struct-AWR} minus \texttt{Flat-AWR} ($+2.64\pp$, $95\%$ CI $[-4.20, +9.08]$) excludes zero. Accordingly, the $+30.57\pp$ gain belongs strictly to the complete receding-horizon \texttt{Struct-AWR} recipe over shared \texttt{Frozen-Base}, without claiming an isolated topology gain over \texttt{Flat-AWR}. At inference time, drawing $K = 8$ critic-reranked candidates yields $+0.49\pp$ ($[-4.30, +5.27]$) on \texttt{Struct-AWR} ($90.43\%$) and negative point estimates ($-1.46$ to $-6.05\pp$) across the other three cells (full per-source ledger in Appendix~\ref{app:cohort_a}, Table~\ref{tab:app_sources}).

Comparing the $C = 5, E = 2$ residual path against the $C = 5, E = 5$ direct handover path over critic milestones $q \in \{0, 2{,}048, 4{,}096, 8{,}192\}$ reveals a clear two-phase training trajectory (Fig.~\ref{fig:cohort_a_source}(b)). Without learned updates, executing the frozen five-slot base-target preview open-loop achieves only $26.56\%$ on validation and $20.31\%$ on holdout stairs, illustrating the cost of open-loop five-slot commitment without $50\,$Hz feedback. Pure direct prediction without a skip connection (\texttt{NoSkip-BC}) completes $1{,}024$ prefill behavior-cloning updates at $q = 0$ ($4.49\%$ validation) before continuing online DPG and twin-Q updates over $q \in (0, 8{,}192]$ ($0.00\%$, $0/1{,}024$, on unseen holdout). Within the four skip-connected direct arms crossing $\tanh$-bounded versus unbounded corrections and unmasked ($p = 0$) versus $50\%$-masked reference previews (where \texttt{Bound-Mask50} routes masked training samples through the linear branch), every arm exhibits an early validation drop by critic update $q = 2{,}048$: on the best arm (\texttt{Bound-Vis}), validation completion drops by $-14.45\pp$ ($[-22.27, -5.66]$) from $18.55\%$ ($95/512$) to $4.10\%$ ($21/512$), and both the $q = 2{,}048 - 0$ validation change contrast of bounding ($+0.49\pp$ $[-5.76, +6.84]$) and its contemporaneous $q = 2{,}048$ level contrast ($+2.05\pp$ $[-0.20, +5.57]$) span zero. Between $q = 4{,}096$ and $q = 8{,}192$, however, $\tanh$-bounded corrections recover steeply: \texttt{Bound-Vis} reaches $48.63\%$ on validation and $47.85\%$ ($[34.57, 62.50]$) on unseen holdout stairs at $q = 8{,}192$, while \texttt{Bound-Mask50} reaches $33.11\%$ ($[23.44, 45.41]$) on holdout, versus $15.72\%$ (\texttt{Lin-Vis}) and $3.32\%$ (\texttt{Lin-Mask50}). Across the skip-connected four-cell factorial, $\tanh$ bounding produces a $+30.96\pp$ ($[+20.95, +41.55]$) endpoint recovery main effect, while removing preview masking adds $+13.57\pp$ ($[+3.81, +23.34]$) with a negligible interaction ($+2.34\pp$ $[-6.74, +12.01]$). Even at its recovered peak ($47.85\%$), five-slot direct handover trails two-slot receding-horizon residual replanning ($89.94\%$) by more than $42\pp$, motivating our focus on adapting the strong $C = 5, E = 2$ residual controller throughout the remainder of the paper.

\section{Pre-Contact Action Selection and Short-Budget Protected Updating (Cohort~A)}
\label{sec:precontact_short}

Given the strong $89.94\%$ receding-horizon source policy from Section~\ref{sec:cohort_a_source}, we first evaluate two fast adaptation levers on Cohort~A under the $d_{\mathrm{GT}} \le 0.40\,$m pre-riser handover protocol: selecting among candidate actions before first riser contact without updating policy weights, and updating policy weights over $12$--$24$ single-stream episodes on \texttt{Eccentric-Load} (Domain~A, $+2.0\,$kg reversed to the right side on $76$--$99\,$mm risers) and \texttt{Low-Friction} (Domain~B, unloaded $\mu = 0.25$ on $76$--$99\,$mm risers) while tracking retention on unseen prior source stair families (\texttt{Offset} and \texttt{Transition}).

\subsection{Pre-Contact Snapshot Negative Control and Counterfactual Branching Funnel}
\label{sec:precontact}

When a strong policy encounters a shifted stair, an appealing zero-update strategy is to compare multiple candidate first blocks before contact and execute the highest-scoring option. A snapshot-restore dispersion negative control first tests whether identical archived physical states replay deterministically across parallel simulation slots: restoring episode-start states (\texttt{pre\_t0}, $10$-slot window, $64$ entries) produces $0/64$ first-block trajectory divergences and $0/64$ termination-category flips (median per-entry max return spread $7.8 \times 10^{-8}$), whereas restoring energetic mid-climb contact states at slot~$250$ ($5.0\,$s, \texttt{pre\_t250}, $750$-slot window, $64$ entries) produces identical first-block commands ($0/64$ command differences) yet diverges in first-block observations on $64/64$ entries and flips the discrete termination category on $32/64$ entries (median maximum survival-time span $19$ control slots across all $64$ states and $279$ control slots across the $32$ flipped states; median per-entry max return spread $7.26$), while in the paired candidate-ranking probe within-state Spearman rank correlation between twin-critic $Q_{\min}$ and realized return remains near zero ($-0.0322$ to $+0.0277$). Strong post-contact trajectory sensitivity therefore does not directly translate into causal pre-action ranking power.

\begin{figure*}[t]
\centering
\includegraphics[width=\textwidth]{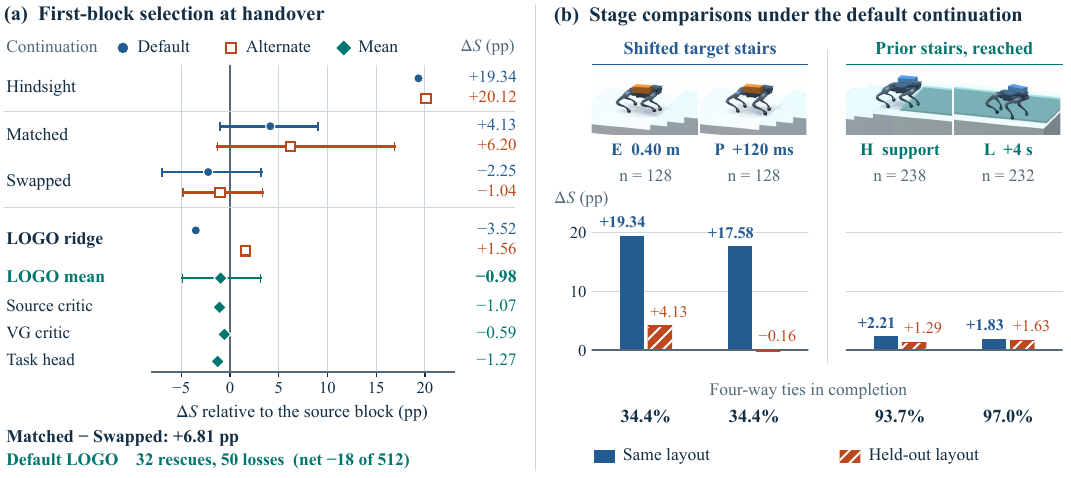}
\caption{First-block selection in Cohort~A. (a) Hindsight uses outcomes in the same simulation layout. Matched and swapped evaluations hold out a layout and either keep or change the continuation policy. LOGO ridge uses pre-action information on held-out geometries. Diamonds and the matched minus swapped contrast weight the two continuations equally. The default LOGO count covers $512$ positions across $128$ handover states. Whiskers show paired $95\%$ intervals where available. (b) The two stage groups use different samples. Illustrations use recorded 19-dimensional world poses of the residual controller. E and P share a Domain~A run. H and L come from separate Offset runs with matching geometry and seed, whose first support times differ by $10\,$ms.}
\label{fig:precontact}
\end{figure*}

To quantify the true upper bound and causal realizability of pre-contact selection, we execute a $36{,}792$-rollout counterfactual branching benchmark across $1{,}186$ reached start states ($1{,}314$ state--continuation evaluations across four permuted parallel world-row simulation layouts $\times 7$ actions $= 36{,}792$, testing contact-solver row-order reproducibility rather than separate entry geometries). At each state, we branch $7$ first-block ($E = 2$) actions---four real policy candidates (\texttt{Source}, \texttt{Cand-AWR}, \texttt{Cand-VG}, \texttt{Cand-Dist}) plus three RMS-magnitude-matched random controls ($21{,}024$ policy branches plus $15{,}768$ random-control branches; our main comparison evaluates the four policy candidates)---and continue each branch under fixed $12$-episode online-adapted continuation policies initialized from the same source seed: \texttt{Default} (\texttt{Cand-AWR}) and \texttt{Alternate} (\texttt{Cand-VG}). Four stages separate target approach from reached landings: target-domain handover \texttt{E} ($d_{\mathrm{GT}} \le 0.40\,$m on shifted Domains~A/B, $128$ states, dual continuations), pre-support \texttt{P} ($+6$ control slots $= 120\,$ms / $3$ blocks after \texttt{E} before any top-platform support, $128$ states, \texttt{Default} continuation), first valid \texttt{PRE} decision block after latching top-platform support \texttt{H} ($238 / 237$ reached starts sampled from prior \texttt{Offset}/\texttt{Transition} climbs), and post-support landing \texttt{L} ($+800$ physics substeps $= +4.0\,$s after latching top-platform support, $232 / 223$ reached starts).

The resulting funnel in Fig.~\ref{fig:precontact}(a) attenuates sharply from hindsight leverage to causal pre-action selection. Selecting the post-contact winning candidate for the exact realized world-row layout at stage \texttt{E} yields $+19.34\pp$ under \texttt{Default} and $+20.12\pp$ under \texttt{Alternate} over always playing the source block, showing that early action choice genuinely alters stair outcomes. Applying the winning candidate identified on three parallel world-row layouts to the held-out fourth layout of the identical state and geometry, however, cuts that gain to $+4.13\pp$ ($[-1.01, +9.05]$, \texttt{Default}) and $+6.20\pp$ ($[-1.29, +16.88]$, \texttt{Alternate}), with both $95\%$ CIs spanning zero. Worse, rolling out the cross-layout winner identified under one continuation policy beneath the swapped continuation shifts the completion difference vs.\ \texttt{Source} to $-2.25\pp$ ($[-6.95, +3.21]$) and $-1.04\pp$ ($[-4.85, +3.32]$). This $+6.81\pp$ symmetric matched-minus-swapped gap ($+6.38\pp$ $[+0.60, +12.35]$ on \texttt{Default}; $+7.24\pp$ $[+0.93, +15.01]$ on \texttt{Alternate}) indicates that which first block succeeds depends tightly on how downstream feedback responds to it rather than on a policy-invariant impulse.

Causal out-of-geometry selection fails accordingly. Training an eight-fold leave-one-geometry-out (LOGO) ridge selector on pre-action state and candidate features yields a symmetric out-of-fold gain of $-0.98\pp$ ($[-4.88, +3.13]$; $-3.52\pp$ \texttt{Default}, $+1.56\pp$ \texttt{Alternate}). On \texttt{Default} ($512$ positions), the LOGO selector switches away from the source candidate on $336/512$ positions ($65.6\%$), rescuing $32$ failures ($6.25\%$) while forfeiting $50$ previously successful climbs ($9.77\%$). Three archived causal selectors corroborate this null result: the source critic $Q_{\mathrm{src}}$ ($-1.07\pp$), the value-gradient critic $Q_{\mathrm{vg}}$ ($-0.59\pp$), and the auxiliary \texttt{TaskHead} ($-1.27\pp$). Stage progression in Fig.~\ref{fig:precontact}(b) further shows why late selection offers even less leverage: once the robot latches top-platform support (\texttt{H}) or continues $+4.0\,$s post-support (\texttt{L}) on reached prior-stair climbs, $93.7\%$ and $97.0\%$ of four-candidate comparisons end in four-way ties, compressing even same-layout hindsight gains to $+2.21\pp$ and $+1.83\pp$. Without updating downstream closed-loop behavior, pre-contact selection cannot reliably improve a strong stair policy on unseen geometries.

\begin{figure*}[t]
\centering
\includegraphics[width=\textwidth]{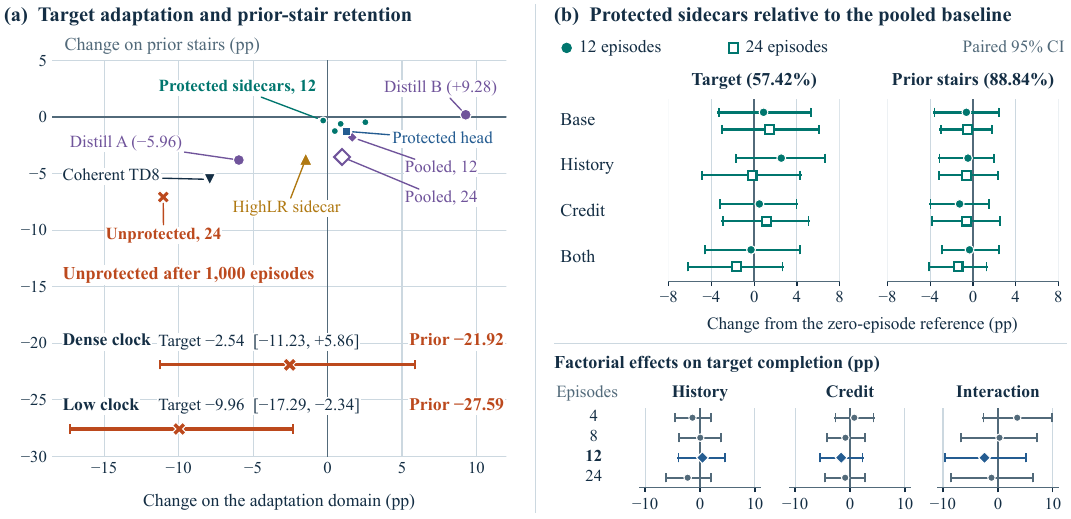}
\caption{Online updating in Cohort~A. (a) The protection ladder shows changes from each arm's initial level at $24$ episodes. Full-Distill shows eccentric load (A) and low friction (B) at $12$ episodes, with target changes in parentheses. Diamonds pool both domains. For the unprotected runs at $1{,}000$ episodes, prior-stair point estimates come from Table~\ref{tab:app_exploration}, H2. Horizontal whiskers cover target changes only. (b) Protected sidecars use the pooled baseline in parentheses. Teal points in (a) show those four arms at $12$ episodes. The lower panels show the main effects and full interaction. Diamonds mark the primary $12$-episode contrast. All whiskers show paired $95\%$ intervals.}
\label{fig:cohort_a_plane}
\end{figure*}

\begin{table*}[t]
\centering
\caption{Cohort A completion after online updates and changes from zero episodes}
\label{tab:cohort_a_online}
\fontsize{8.25pt}{9.55pt}\selectfont
\setlength{\tabcolsep}{2.15pt}\renewcommand{\arraystretch}{1.04}
\begin{tabular*}{\linewidth}{@{\extracolsep{\fill}}lrrrrcrrrc@{}}
\toprule
 &  & \multicolumn{4}{c}{Target domain} & \multicolumn{4}{c}{Prior stairs} \\
\cmidrule(lr){3-6}\cmidrule(lr){7-10}
Update & $n$ & $H$ & $U$ & $S$ & $\Delta S$ (pp) & $H$ & $U$ & $S$ & $\Delta S$ (pp) \\
\midrule
\multicolumn{10}{@{}l@{}}{\textcolor[HTML]{155C63}{\textbf{A\quad Protection ladder and pooled Full-Distill. Each change uses the same arm at $n=0$.}}} \\
Unprotected-Full & 24 & 50.98 & 2.54 & 48.44 & $-11.04$\, $[-17.48, -4.20]$ & 90.82 & 9.18 & 81.64 & $-7.08$\, $[-13.43, -0.73]$ \\
Protected-Head & 24 & 63.38 & 4.88 & 58.50 & $+1.27$\, $[-3.91, +6.74]$ & 94.24 & 6.88 & 87.35 & $-1.27$\, $[-5.37, +2.78]$ \\
HighLR-Sidecar & 24 & 61.33 & 5.76 & 55.57 & $-1.46$\, $[-6.64, +3.61]$ & 95.41 & 10.55 & 84.86 & $-3.71$\, $[-10.60, +1.95]$ \\
HighLR-CoherentTD8 & 24 & 59.96 & 7.42 & 52.54 & $-7.91$\, $[-15.04, -0.20]$ & 94.92 & 11.62 & 83.30 & $-5.52$\, $[-13.58, +1.17]$ \\
\addlinespace[2.1pt]
Full-Distill & 12 & 63.13 & 4.54 & 58.59 & $+1.66$\, $[-4.30, +7.62]$ & 94.92 & 6.18 & 88.75 & $-1.81$\, $[-5.30, +2.10]$ \\
Full-Distill & 24 & 60.60 & 2.69 & 57.91 & $+0.98$\, $[-6.10, +7.91]$ & 93.80 & 6.79 & 87.01 & $-3.54$\, $[-6.30, -0.78]$ \\
\midrule
\multicolumn{10}{@{}l@{}}{\textcolor[HTML]{155C63}{\textbf{B\quad Protected sidecars. Pooled $n=0$ completion is 57.42\% on target and 88.84\% on prior stairs.}}} \\
Sidecar-Base & 12 & 63.38 & 5.08 & 58.30 & $+0.88$\, $[-3.32, +5.32]$ & 95.65 & 7.42 & 88.23 & $-0.61$\, $[-3.59, +2.44]$ \\
Sidecar-Hist & 12 & 65.14 & 5.18 & 59.96 & $+2.54$\, $[-1.71, +6.64]$ & 95.85 & 7.47 & 88.38 & $-0.46$\, $[-3.13, +1.94]$ \\
Sidecar-Cred & 12 & 64.16 & 6.25 & 57.91 & $+0.49$\, $[-3.20, +3.96]$ & 95.56 & 7.96 & 87.60 & $-1.25$\, $[-3.98, +1.49]$ \\
Sidecar-Hist+Cred & 12 & 63.57 & 6.45 & 57.13 & $-0.29$\, $[-4.61, +4.27]$ & 95.61 & 7.08 & 88.53 & $-0.32$\, $[-2.91, +2.43]$ \\
\bottomrule
\end{tabular*}
\par\vspace{2.2pt}\noindent\parbox{\linewidth}{\fontsize{7.65pt}{8.8pt}\selectfont\raggedright $H$, $U$ and $S$ are percentages. Brackets denote paired 95\% intervals. The ladder uses 512 target and 1,024 prior cells after repeat averaging. Full-Distill pools two rosters. At $n=24$, the difference in changes for Protected-Head versus Unprotected-Full is $+12.30$\, $[+4.00, +20.70]$ pp on target and $+5.81$\, $[-1.32, +12.60]$ pp on prior stairs. Cross-domain transfer for Full-Distill is $-15.28$\, $[-24.66, -5.08]$ pp. Table~\ref{tab:app_milestones} gives both baselines and the factorial contrasts. At $n=12$, the minimum detectable target effects at 80\% power are 6.00 pp for history and 5.51 pp for credit.}
\end{table*}

\subsection{Short-Budget Forgetting, Protection Ladder, and Orthogonal Protected Sidecar}
\label{sec:short_retention}

We next evaluate single-stream online policy updating across $n \in \{4, 8, 12, 24\}$ episodes (plus $1{,}000$-episode long-horizon controls) on \texttt{Eccentric-Load} (Domain~A) and \texttt{Low-Friction} (Domain~B), tracking both own-domain strict completion ($\Sown$) and prior-stair retention ($\Sret$) on unseen \texttt{Offset} and \texttt{Transition} stairs.

Unconstrained online fine-tuning severely erodes prior-stair capability without delivering reliable target gains. Over $1{,}000$ episodes, unprotected full-network updating changes own-domain completion by $-2.54\pp$ ($[-11.23, +5.86]$) under an initially dense update clock and $-9.96\pp$ ($[-17.29, -2.34]$) under a low update clock (Fig.~\ref{fig:cohort_a_plane}(a) and Table~\ref{tab:app_exploration}, H2), while equal-weight prior-stair retention falls by $-21.92\pp$ and $-27.59\pp$. Even at $n = 12$--$24$ episodes, full-network updating with source-policy distillation (\texttt{Full-Distill}, pooled across two rosters sharing the eight sources; $32$ streams, $40{,}960$ rollouts) averages $+1.66\pp$ ($[-4.30, +7.62]$) own-domain change and $-1.81\pp$ ($[-5.30, +2.10]$) retention at $n = 12$. That pooled average masks a sharp physical split: \texttt{Low-Friction} improves by $+9.28\pp$ ($[+1.95, +17.48]$, retention $+0.20\pp$), whereas \texttt{Eccentric-Load} drops by $-5.96\pp$ ($[-18.16, +5.57]$, retention $-3.81\pp$). By $n = 24$, pooled \texttt{Full-Distill} own-domain change fades to $+0.98\pp$ ($[-6.10, +7.91]$), retention slips to $-3.54\pp$ ($[-6.30, -0.78]$), and cross-domain transfer plunges by $-15.28\pp$ ($[-24.66, -5.08]$).

To isolate protection mechanisms at $24$ episodes, we run a four-arm protection ladder ($81{,}920$ rollouts, Table~\ref{tab:cohort_a_online} Panel~A) comparing \texttt{Unprotected-Full}, \texttt{Protected-Head} (actor final layer only with online source anchor and critic warmup $q = 24$), \texttt{HighLR-Sidecar} (high learning rate $10^{-4}$ without nominal replay), and \texttt{HighLR-CoherentTD8} (adding $\mathrm{AR}(1)$ coherent exploration and eight-block bootstrapping). Because zero-episode realizations vary slightly across arms, we report both same-milestone level differences and baseline-adjusted difference-in-differences (DiD). At $n = 24$, \texttt{Protected-Head} outperforms \texttt{Unprotected-Full} by $+10.06\pp$ ($[+2.73, +18.07]$) same-milestone and $+12.30\pp$ ($[+4.00, +20.70]$) DiD on own-domain completion, and by $+5.71\pp$ ($[+0.24, +11.08]$) same-milestone and $+5.81\pp$ ($[-1.32, +12.60]$) DiD on retention. This advantage arises from preventing \texttt{Unprotected-Full}'s collapse ($-11.04\pp$ own, $-7.08\pp$ retention) rather than from strong positive target adaptation ($+1.27\pp$ own, $-1.27\pp$ retention). Omitting nominal replay distillation in \texttt{HighLR-Sidecar} drops pooled retention by $-3.71\pp$ at $n = 24$; on the sensitive \texttt{Low-Friction} $\to$ \texttt{Offset} slice, strict completion falls from $89.84\%$ to $76.76\%$ ($-13.09\pp$) even as top-platform reach edges up ($H$: $99.22\% \to 99.80\%$), because post-support absorption more than doubles ($U$: $9.38\% \to 23.05\%$, $+13.67\pp$). Meanwhile, the prespecified $n = 12$ contrast between \texttt{HighLR-CoherentTD8} and \texttt{Unprotected-Full} yields $-3.71\pp$ ($[-12.01, +4.59]$) own DiD and $+0.15\pp$ ($[-5.22, +5.32]$) retention DiD.

Building on these diagnostics, we execute a single-roster $2 \times 2$ orthogonal protected-sidecar factorial ($81{,}920$ evaluations: $4$ arms $\times 5$ milestones $\times 4{,}096$ rollouts; averaging the two repeats per cell yields $512$ own-domain, $512$ cross-domain, and $1{,}024$ retention unique positions per arm-milestone). On the policy side, the \texttt{Struct-AWR} actor trunk is frozen and only a zero-initialized \texttt{ActorHistorySidecar} ($11{,}299$ trainable parameters) updates, while both online twin critics plus newly attached \texttt{CriticHistorySidecar} modules ($24{,}512$ added parameters each) remain trainable. All four arms share an online source anchor ($\beta = 0.01$) and an amplitude-normalized nominal replay distillation loss over $16$ archived nominal states ($8$ \texttt{Offset}, $8$ \texttt{Transition}) across the $24$ active two-slot residual coordinates:
\begin{equation}
\Lnomw(\theta) = \frac{0.01}{16 \cdot 24}\sum_{j=1}^{16}\sum_{l=1}^{24}\left(\frac{\mu_{\theta,jl}^{\mathrm{pre}} - \mu_{\mathrm{src},jl}^{\mathrm{pre}}}{\rho_l}\right)^2.
\label{eq:lnom}
\end{equation}
The first orthogonal factor (\textbf{Factor~Hist}, $\Mhist$) supplies a $250$-dimensional multi-block causal history summary $h_b = [\mu_7, \mu_{15}, \mu_7 - \mu_{15}, c_b]$ over $15$ decision blocks ($600\,$ms) of an $83$-dimensional causal proprioceptive, residual, tracking-error, and guard-deviation frame, contrasted against zeroed $0_{250}$ input into the identical $484$-dimensional network. The second factor (\textbf{Factor~Credit}, $\Mcred$) introduces a five-element survival-aligned reward and timeout-bootstrap intervention. Letting $B_{t^-} \in \{0, 1\}$ denote the training-time top-load reward proxy latch entering slot $t$ (requiring vertical foot support $\ge 0.5\,mg$, distinct from the pure $F_z > 0$ evaluation referee $H$), $m_q$ the minimum joint-limit margin, $p_t$ the pre-guard proposal, and $q_{\mathrm{exec},t}$ the executed target, Factor~Credit adds to valid training slots
\begin{equation}
\begin{aligned}
P_q &= \left(\frac{[0.08 - m_q]_+}{0.10}\right)^2, \qquad
P_g = \frac{\|q_{\mathrm{exec},t} - p_t\|_2^2}{\max(\|\bm{\rho}\|_2^2,\, 10^{-6})}, \\
\Delta r_t &= -0.02(2 P_q + P_g) + 3.0\,\mathbf{1}_{\text{first proxy}} \\
&\quad + B_{t^-}\!\big[0.5\min(\Delta x_t, 0.006) - 2\Delta x_t \\
&\qquad\qquad - 0.03(v_y^2 + \omega_z^2)\big],
\end{aligned}
\label{eq:credit_delta}
\end{equation}
and disables terminal bootstrapping ($\mathbf{1}_{\mathrm{boot}} = 0$) on natural timeouts that never latched the top-load proxy.

Fig.~\ref{fig:cohort_a_plane} and Table~\ref{tab:cohort_a_online} (Panel~B) define the operating envelope of short-budget protected updates. Combining the frozen actor trunk, zero-initialized sidecar, online source anchor, and nominal replay distillation~\eqref{eq:lnom} confines mean prior-stair retention changes across all four arms to $-1.25$ to $-0.32\pp$ at $n = 12$ and $-1.39$ to $-0.51\pp$ at $n = 24$, avoiding the $-13.09\pp$ loss observed on the \texttt{Low-Friction} $\to$ \texttt{Offset} slice under the unanchored high-rate control. Yet neither causal history nor combined credit establishes a positive average target increment: at $n = 12$, $\Mhist = +0.44\pp$ ($[-3.91, +4.49]$) and $\Mcred = -1.61\pp$ ($[-5.42, +2.29]$), with $\mde = 6.00\pp$ and $5.51\pp$, respectively. Telemetry diagnostics confirm that this near-null outcome does not reflect frozen weights: across $67{,}124$ fixed replay states, post-projection two-slot action displacement grows monotonically from $0.000\mrad$ at $n = 0$ to $1.366$--$1.667\mrad$ at $n = 12$ and $3.495$--$4.353\mrad$ at $n = 24$ (target-to-in-anchor-nominal ratio $1.021\times$--$1.106\times$, updating over $131.78$ critic and $53.63$ actor steps at $n = 12$, rising to $267.52$ and $121.48$ at $n = 24$). In addition, conditional onboard-ray calibration at the privileged handover trigger ($d_{\mathrm{GT}} \le 0.40\,$m) achieves $100.0\%$ hit rate across $2{,}304$ and $1{,}536$ archived snapshots (median offset $0.203$--$0.204\,$m), yet $16.9\%$ and $16.7\%$ of snapshots exhibit $>12\,$mm spatial offset residuals ($0.86\times$ the $14\,$mm nominal single-block forward travel at $0.35\,$m/s, rather than simulated sensor latency), showing that static snapshot calibration does not guarantee closed-loop trigger equivalence. Because an unconditioned fixed-source policy gains little from $24$ episodes of protected sidecar RL, Cohort~B next tests whether explicitly conditioning the policy on physical parameters and identifying dynamics online overcomes this ceiling.

\section{Dynamics Conditioning, Online Identification, and Non-Stationary Switching (Cohort~B)}
\label{sec:dynamics_id}

Cohort~B shifts from a single-domain source policy to sixteen independently trained dynamics-conditioned policies ($s_{10}$--$s_{25}$) sharing the same $50\,$Hz base controller and $C = 5, E = 2$ residual interface. Over $1{,}532{,}160$ closed-loop rollouts, we isolate what explicit four-dimensional physical conditioning and recursive online identification can and cannot achieve across stationary, out-of-distribution, and non-stationary switching regimes.

\subsection{Four-Dimensional Physical Coordinate, Control Envelope, and Recursive Filter}
\label{sec:cohort_b_math}

Each physical perturbation in the source prior and shift suites is represented by a four-dimensional normalized coordinate capturing torso payload mass $\Delta m$ (in kg), longitudinal and lateral payload offsets $(x_p, y_p)$ (in meters), and stair/ground friction $\mu$:
\begin{equation}
e = \left[\frac{\Delta m}{1.6},\; \frac{\Delta m\,(x_p - 0.05)}{0.128},\; \frac{\Delta m\, y_p}{0.128},\; \frac{1.0 - \mu}{0.6}\right]^\top \in \R^4.
\label{eq:e_coord}
\end{equation}
The nominal origin $e = \mathbf{0}$ corresponds to $\Delta m = 0\,$kg and $\mu = 1.0$; both \texttt{Nominal-All} and \texttt{K\_weak\_motor} therefore map to $e = \mathbf{0}$ because proportional joint-gain scaling $g$ lies outside $\R^4$. The Cohort~B source prior $\mathcal{E}_{\mathrm{src}}$ draws load and friction independently ($\operatorname{Corr}(e_1, e_4) \equiv 0$) with $12.25\%$ exact-origin mass, covering payload up to $+1.6\,$kg and friction down to $\mu = 0.40$ inside the unit box $[-1, 1]^4$ (with one-sided non-negative axes $e_1, e_4 \ge 0$). Before commissioning the sixteen-source cohort, a $3{,}072$-episode stress diagnostic on the unconditioned base stack confirmed that eccentric lateral loading creates sharp directional asymmetry: shifting payload right versus left drops completion by $-14.84\pp$ on mild risers and $-24.22\pp$ on steep risers (interaction $-9.38\pp$, zero-load steep-minus-mild drop $-9.96\pp$), establishing the need for signed roll-torque conditioning ($e_3$).

We compare four conditioning and inference tiers sharing the identical sixteen training seeds and $C = 5, E = 2$ residual architecture:
\begin{itemize}[leftmargin=*,itemsep=1.5pt]
\item \textbf{\texttt{S1} (Unconditioned Actor Baseline):} Trained over the identical prior $\mathcal{E}_{\mathrm{src}}$ with $e$ withheld from the actor (always receiving $z = \mathbf{0}$), while twin-Q critics still receive privileged $e$ during source training.
\item \textbf{\texttt{S2} (Privileged Teacher):} Conditioned directly on ground-truth $e_{\mathrm{true}}$ during training and evaluation.
\item \textbf{\texttt{S4-T0} (DAgger-Distilled Student):} Consumes the same $15$-block causal history summary as Cohort~A ($14$ committed blocks plus current \texttt{PRE} block $\to 250\,$D summary, with shared $0.20$ joint-mask dropout on the three previous-residual slices during training) and trains via $4$ closed-loop DAgger rounds around frozen \texttt{S2} ($4{,}096$ parallel worlds per round: round~$0$ zeroes the pre-jitter raw estimate, and all four collection rounds inject concentrated Gaussian micro-jitter $\sigma = 0.05$ before applying $\Tenv$), regressing directly onto $e \in \R^4$ via MSE ($16{,}384$ worlds per source; on the cumulative pool at batch size $4{,}096$, each regression head sweeps $64$ passes per round for $64 \times (1 + 2 + 3 + 4) = 640$ Adam updates processing $2{,}621{,}440$ sampled block examples per source---$3{,}200$ head updates across one main and four auxiliary heads, $512$ dynamics-head updates, and $129.88\,$M valid decision blocks across $16$ sources; $12.25\%$ exact-origin mass comes directly from $\mathcal{E}_{\mathrm{src}}$). Matched-backbone first-eight-source ablations also evaluate pure history conditioning without explicit physical coordinates (\texttt{S3-Matched}), simulated-response internal modeling (\texttt{S-HIM}~\cite{long2024himloco}), robust adaptation (\texttt{T0-GRAM}~\cite{queeney2025gram}), and momentum-smoothed estimation (\texttt{T-MoMo}).
\item \textbf{\texttt{S4-T1} (Recursive Physical-Response Filter):} Maintains a Gaussian posterior $\mathcal{N}(z_b, P_b)$ updated at $25\,$Hz from $30$-dimensional one-block (two-slot, $40\,$ms) physical state increments $\Delta s_b^{\mathrm{phys}} \in \R^{30}$ (base angular velocity, projected gravity, and $12$-joint positions and velocities, indices \texttt{[0:6] + [11:35]}) using a learned local affine response model:
\begin{equation}
\widehat{\Delta s}_b^{\mathrm{phys}}(X_b, z) = g_{\mathrm{nom}}(X_b) + J_\eta(X_b)\, z,
\label{eq:affine_response}
\end{equation}
where $X_b \in \R^{357}$ concatenates the $250\,$D $15$-block causal history summary, $47\,$D normalized current proprioception, $12\,$D previous joint target, $24\,$D current two-slot executed joint targets, and $24\,$D current two-slot teacher reference targets; $g_{\mathrm{nom}}(X_b) \in \R^{30}$ predicts the nominal increment and $J_\eta(X_b) \in \R^{30 \times 4}$ denotes learned local affine response coefficients (not an analytical physical Jacobian).
\end{itemize}

To prevent out-of-distribution latent estimates from extrapolating linearly into unsafe policy actions while leaving in-box coordinates untouched, every inferred coordinate $z \in \R^4$ passes through a piecewise-$C^1$ in-box-identity control envelope $\Tenv(z)$ with one-sided clamping $\tilde{z}_j = \max(0, z_j)$ for $j \in \{1, 4\}$ and $\tilde{z}_j = z_j$ for $j \in \{2, 3\}$:
\begin{equation}
\Tenv(z)_j =
\begin{cases}
\tilde{z}_j, & |\tilde{z}_j| \le 1.0, \\
\operatorname{sgn}(\tilde{z}_j)\big(1.0 + 0.5\tanh\delta_j\big), & |\tilde{z}_j| > 1.0,
\end{cases}
\label{eq:envelope}
\end{equation}
where $\delta_j = (|\tilde{z}_j| - 1.0) / 0.5$. Each stream applies a single weak initial prior $\Lambda_0 = 0.25\,I_4$ in solves so that the entering precision before block~$b$ is $R_b^- = \Lambda_0 + G_b^- \in \R^{4 \times 4}$ with entering estimate $z_b^-$ (the only latent fed into block-$b$ control via $\Tenv(z_b^-)$). Per source, an independent $4{,}096$-world calibration set (\texttt{src\_calib}) drawn from the mixed source prior $\mathcal{E}_{\mathrm{src}}$ calibrates a single $30\,$D diagonal measurement precision $W$ and a single scalar autocorrelation inflation factor $\tau$, while only the gating threshold $\delta_{\mathrm{gate}}$ is stratified across four gait-phase $\times$ observation-count ($< 5$ vs.\ $\ge 5$ blocks) $99$th-percentile cells (empty cells fall back to the same-count stratum). At block end, forming $y_b = \Delta s_b^{\mathrm{phys}} - g_{\mathrm{nom}}(X_b)$, prior innovation $d_b = y_b - J_\eta(X_b) z_b^-$, $H_b^J = J_\eta(X_b)^\top W J_\eta(X_b)$, and $v_b = J_\eta(X_b)^\top W d_b$, the $4 \times 4$ Woodbury identity~\cite{haack2025mass} evaluates the normalized innovation statistic $u_b$ under $S_b = W^{-1} + J_\eta (R_b^-)^{-1} J_\eta^\top \in \R^{30 \times 30}$ and updates the posterior via $4 \times 4$ Cholesky solves:
\begin{equation}
\begin{aligned}
u_b^2 &= \tfrac{1}{30}\Bigl[d_b^\top W d_b - v_b^\top\bigl(R_b^- + H_b^J\bigr)^{-1} v_b\Bigr]_+, \\
w_b &= \tau^{-1}\min\!\Bigl(1,\; \frac{\delta_{\mathrm{gate}}}{\max(u_b, 10^{-6})}\Bigr), \\
R_b^+ &= R_b^- + w_b H_b^J, \qquad z_b^+ = z_b^- + \bigl(R_b^+\bigr)^{-1} w_b v_b,
\end{aligned}
\label{eq:woodbury_step}
\end{equation}
setting $z_{b+1}^- = z_b^+$ for the next block so executed block-$b$ targets in $X_b$ enter strictly causally after block~$b$ completes. Under non-stationary regime switching (\texttt{S4-T1-RW}), inserting an eigendecomposed random-walk process-noise prediction step between updates prevents precision saturation while preserving the posterior mean ($z^- = z$, zero decay toward origin) and enforcing the matching $0.25$ prior eigenvalue floor:
\begin{equation}
R^- = U\,\operatorname{diag}\!\left(\max\!\left(0.25,\; \frac{r_j}{1 + q^* r_j}\right)\right) U^\top,
\label{eq:rw_update}
\end{equation}
where $R = U \operatorname{diag}(r_1, \dots, r_4) U^\top$ and $q^* = 0.0001$ is selected on a separate development grid against scalar exponential forgetting (\texttt{S4-T1-Scalar}, $\lambda^* = 0.990$; Appendix~\ref{app:cohort_b}).

\begin{figure}[t]
\centering
\includegraphics[width=\columnwidth]{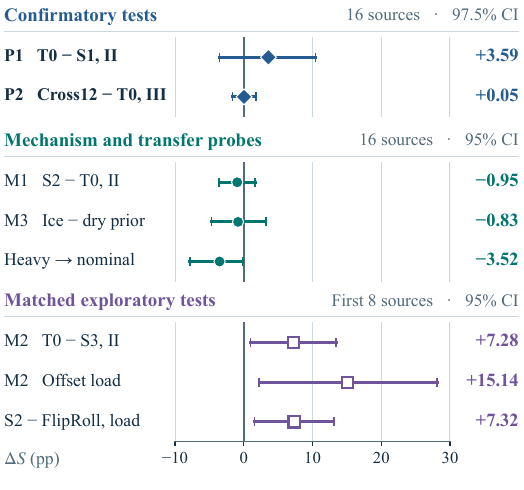}
\caption{Paired completion differences in Cohort~B. P1 and P2 use Bonferroni-adjusted intervals. Other contrasts are exploratory. II and III denote suites. T0 and S3 denote S4-T0 and S3-Matched. Heavy-to-nominal compares the unreset heavy posterior with T0 on nominal stairs. The final two rows test T0 versus S3 and S2 versus S2-FlipRoll on offset loads.}
\label{fig:forest}
\end{figure}

\subsection{Confirmatory Stationary Endpoints vs.\ Matched-Backbone Causal Contrasts}
\label{sec:confirmatory}

Fig.~\ref{fig:forest} and Table~\ref{tab:cohort_b_stationary} separate our prespecified sixteen-source confirmatory endpoints from matched first-eight-source mechanistic ablations, clarifying where explicit dynamics conditioning improves climbing and where it saturates.

\begin{table*}[t]
\centering
\caption{Stationary completion by cohort B comparison and source count}
\label{tab:cohort_b_stationary}
\fontsize{8.45pt}{9.75pt}\selectfont
\setlength{\tabcolsep}{2.6pt}\renewcommand{\arraystretch}{1.04}
\begin{tabular*}{\linewidth}{@{\extracolsep{\fill}}rlllrrrc@{}}
\toprule
Sources & Evaluation & Intervention & Reference & Interv. (\%) & Ref. (\%) & $\Delta S$ (pp) & Paired CI \\
\midrule
\multicolumn{8}{@{}l@{}}{\textcolor[HTML]{155C63}{\textbf{A\quad Prespecified suite contrasts, 97.5\% Bonferroni intervals}}} \\
16 & P1 / Suite II & S4-T0 & S1 & 72.95 & 69.36 & $+3.59$ & $[-3.54, +10.45]$ \\
16 & P2 / Suite III & Cross12 & S4-T0 & 15.31 & 15.26 & $+0.05$ & $[-1.65, +1.75]$ \\
\midrule
\multicolumn{8}{@{}l@{}}{\textcolor[HTML]{155C63}{\textbf{B\quad Additional 16-source comparisons, 95\% intervals}}} \\
16 & M1 / Suite II & S2 & S4-T0 & 72.00 & 72.95 & $-0.95$ & $[-3.56, +1.64]$ \\
16 & Suite III & S4-T1-Intra & S4-T0 & 15.36 & 15.26 & $+0.10$ & $[-1.46, +1.67]$ \\
16 & Nominal-All & Cross12 (heavy) & S4-T0 & 93.21 & 96.73 & $-3.52$ & $[-7.86, -0.20]$ \\
\midrule
\multicolumn{8}{@{}l@{}}{\textcolor[HTML]{155C63}{\textbf{C\quad Exploratory comparisons on the matched first eight sources, 95\% intervals}}} \\
8 & M2 / Suite II & S4-T0 & S3-Matched & 73.58 & 66.31 & $+7.28$ & $[+0.98, +13.43]$ \\
8 & Offset load & S4-T0 & S3-Matched & 61.13 & 46.00 & $+15.14$ & $[+2.25, +28.13]$ \\
8 & Offset load & S2 & S2-FlipRoll & 62.01 & 54.69 & $+7.32$ & $[+1.56, +13.09]$ \\
8 & Low friction & S2-Zero & S2 & 86.13 & 82.71 & $+3.42$ & $[-1.66, +8.20]$ \\
8 & Icy stairs & S2-Zero & S2 & 36.52 & 32.23 & $+4.30$ & $[-3.32, +12.50]$ \\
\bottomrule
\end{tabular*}
\par\vspace{2.2pt}\noindent\parbox{\linewidth}{\fontsize{7.65pt}{8.8pt}\selectfont\raggedright $\Delta S$ uses unrounded intervention and reference rates. Each domain has 2,048 trials per arm for 16 sources or 1,024 for eight. Cross12 uses heavy carryover here for Nominal-All and ice carryover in Table~\ref{tab:app_stationary}. Across all 16 sources, Suite III completion is 14.43\% for S2 and 15.26\% for S4-T0. Table~\ref{tab:app_stationary} gives per-domain rates. On the matched eight sources, Suite II completion is 71.04\%, 74.27\%, 72.66\% for S-HIM, T0-GRAM and T-MoMo, respectively.}
\end{table*}

\begin{figure*}[t]
\centering
\includegraphics[width=\textwidth]{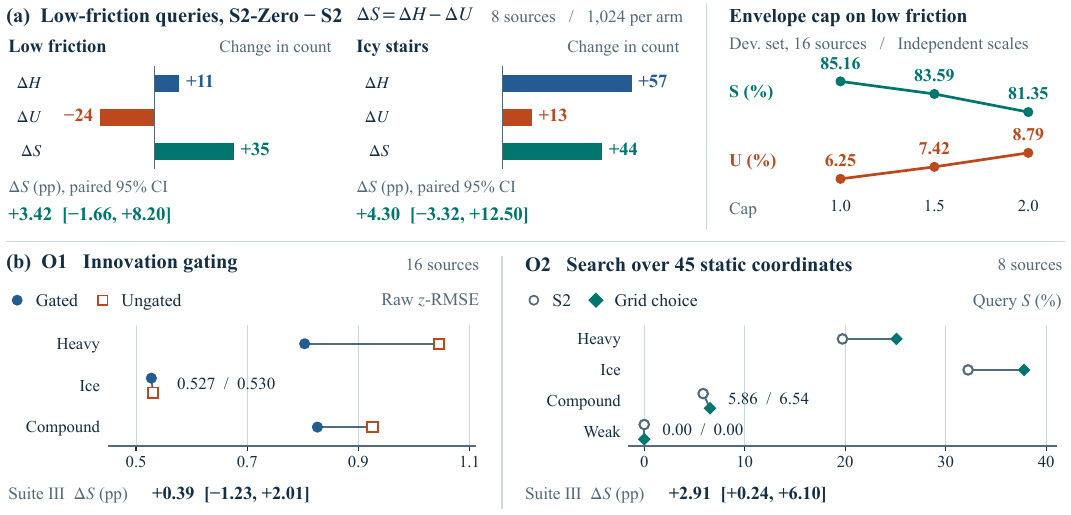}
\caption{Low-friction queries and two probes of the frozen controller. (a) Across $1{,}024$ trials per arm and domain, \texttt{S2-Zero} minus \texttt{S2} increases support counts $H$ on both terrains. Post-support faults $U$ decrease on low-friction stairs and increase on icy stairs. Both paired intervals for completion $S=H-U$ span zero. The cap sweep uses separate scales. (b) O1 compares raw estimation error with and without gating. O2 selects among 45 static coordinates on the development set for each source and domain, then compares the choice with \texttt{S2} on held-out queries. Close markers are separated vertically with values in legend order. Bottom rows give paired 95\% intervals for ungated minus gated and grid choice minus \texttt{S2}.}
\label{fig:oracle_probes}
\end{figure*}

Across all sixteen sources, our two prespecified confirmatory endpoints remain modest or near zero. On \texttt{Suite~II}, distilled conditioning \texttt{S4-T0} averages $72.95\%$ versus $69.36\%$ for unconditioned \texttt{S1}, giving $P1 = +3.59\pp$ ($95\%$ CI $[-2.71, +9.52]$; Bonferroni $97.5\%$ CI $[-3.54, +10.45]$). Although \texttt{S4-T0} leads \texttt{S1} by $+7.13\pp$ on \texttt{A\_ood} ($62.11\%$ vs.\ $54.98\%$), cross-source variance prevents confirmatory significance on pooled \texttt{Suite~II}. On \texttt{Suite~III}, twelve-episode cross-episode filtering \texttt{S4-T1-Cross12} achieves $15.31\%$ versus $15.26\%$ for \texttt{S4-T0}, giving $P2 = +0.05\pp$ ($95\%$ CI $[-1.44, +1.51]$; $97.5\%$ CI $[-1.65, +1.75]$) and indicating a tightly bounded near-zero mean difference. Meanwhile, the sixteen-source teacher--student contrast on \texttt{Suite~II} is \texttt{M1} $= \texttt{S2} - \texttt{S4-T0} = -0.95\pp$ ($[-3.56, +1.64]$), indicating a negligible teacher--student gap. Within the matched first eight sources, explicit physical coordinate conditioning outperforms pure history conditioning (\texttt{S3-Matched}) by \texttt{M2} $= +7.28\pp$ ($[+0.98, +13.43]$) on \texttt{Suite~II} and $+15.14\pp$ ($[+2.25, +28.13]$) on \texttt{A\_ood}. Flipping only the sign of the lateral roll-moment coordinate $e_3$ inside \texttt{S2} (\texttt{S2-FlipRoll}) lowers \texttt{A\_ood} completion by $+7.32\pp$ ($[+1.56, +13.09]$, $62.01\% \to 54.69\%$), verifying direct causal reliance on signed load-moment semantics.

\begin{figure*}[t]
\centering
\includegraphics[width=\textwidth]{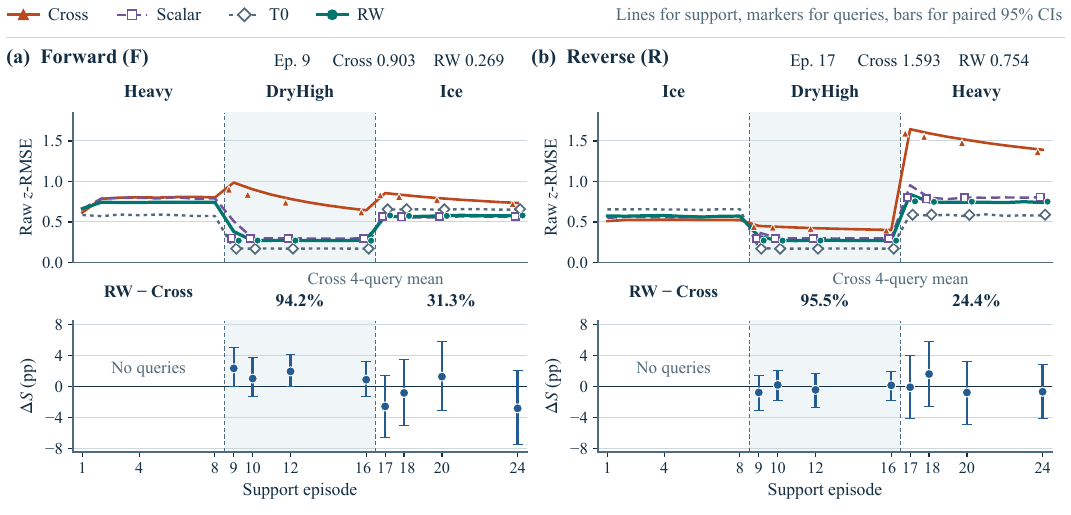}
\caption{Switching schedules across 16 sources. (a) Forward and (b) reverse runs each have three eight-episode regimes. Lines trace the raw four-dimensional $z$-RMSE during support. Markers at the eight queries per direction are offset horizontally for clarity. Below, each point shows the paired completion difference \texttt{RW}$-$\texttt{Cross} with a pointwise 95\% interval. Percentages give the mean \texttt{Cross} completion over four queries in each post-switch regime. Relative to \texttt{Cross}, \texttt{RW} reduces raw error at all 16 queries. The completion interval touches zero at forward episode 9 and crosses zero at the other 15 queries.}
\label{fig:switching}
\end{figure*}

\begin{table*}[t]
\centering
\caption{First query after each regime switch in 16 sources}
\label{tab:switching_summary}
\fontsize{8.4pt}{9.70pt}\selectfont
\setlength{\tabcolsep}{2.6pt}\renewcommand{\arraystretch}{1.04}
\begin{tabular*}{\linewidth}{@{\extracolsep{\fill}}rllrrrrrc@{}}
\toprule
 &  &  & \multicolumn{2}{c}{Raw $z$-RMSE} & \multicolumn{2}{c}{Completion (\%)} & \multicolumn{2}{c}{RW $-$ Cross (pp)} \\
\cmidrule(lr){4-5}\cmidrule(lr){6-7}\cmidrule(lr){8-9}
Order & Episode & Switch & Cross & RW & Cross & RW & $\Delta S$ & 95\% CI \\
\midrule
Forward & 9 & Heavy to dry & 0.903 & 0.269 & 93.16 & 95.51 & $+2.34$ & $[+0.00, +5.03]$ \\
Forward & 17 & Dry to ice & 0.831 & 0.580 & 32.81 & 30.22 & $-2.59$ & $[-6.64, +1.42]$ \\
\addlinespace[2.1pt]
Reverse & 9 & Ice to dry & 0.440 & 0.270 & 95.41 & 94.63 & $-0.78$ & $[-3.13, +1.42]$ \\
Reverse & 17 & Dry to heavy & 1.593 & 0.754 & 25.15 & 25.05 & $-0.10$ & $[-4.15, +3.96]$ \\
\bottomrule
\end{tabular*}
\par\vspace{2.2pt}\noindent\parbox{\linewidth}{\fontsize{7.65pt}{8.8pt}\selectfont\raggedright Each arm has 2,048 trials per query. Dry denotes DryHigh. Table~\ref{tab:app_switching} gives all 16 switching queries and four stationary controls.}
\end{table*}

Flat-approach observability and dry-start contact physics explain both why stationary cross-episode priors add little before contact and when stale memory becomes harmful. In \texttt{B\_stair\_ice}, the $2.0\,$m flat approach itself has dry high friction ($\mu_{\mathrm{start}} = 1.0$) while only the five risers and landing are icy ($\mu_{\mathrm{step}} = 0.18$, used as the diagnostic $e_4$ label). Across the $49.89$ mean pre-riser approach blocks, eccentric and heavy payload coordinates (\texttt{A\_ood}, \texttt{A\_heavy32}) saturate rapidly to $0.162$--$0.198$ raw $z$-RMSE by block $b = 25$ (Appendix~\ref{app:entry_sat}, Fig.~\ref{fig:app_entry_sat}(b)), whereas untouched icy riser friction is physically unobservable on the dry approach (dry-ground contact evidence naturally moves axis-$4$ discrepancy relative to the icy stair label from $0.861$ to $1.092$). Initializing \texttt{B\_stair\_ice} with an icy posterior versus a dry posterior yields \texttt{M3} $= -0.83\pp$ ($[-4.69, +3.22]$, $30.47\%$ vs.\ $31.30\%$) because an icy prior induces minimal pre-riser command shifts ($1.929\mrad$ requested residual, $4.809\mrad$ motor target), and once the robot steps onto the icy risers conservative or zero friction conditioning already matches or exceeds extrapolative conditioning. Conversely, carrying an unreset heavy-payload posterior (\texttt{A\_heavy32}) back onto nominal stairs drops \texttt{Nominal-All} completion from $96.73\%$ to $93.21\%$ ($-3.52\pp$, $[-7.86, -0.20]$), doubling post-support absorption $U$ from $2.73\%$ to $5.47\%$; by contrast, carrying an ice posterior (\texttt{B\_stair\_ice}) back onto \texttt{Nominal-All} yields $97.51\%$ ($+0.78\pp$ $[-0.88, +2.54]$ vs.\ reset \texttt{S4-T0}), showing that stale-memory negative transfer is asymmetric and driven specifically by unreset heavy-load posteriors.

Even exact ground-truth physical coordinates cannot overcome the frozen policy's control surface on severe shifts: privileged \texttt{S2} reaches only $14.43\%$ on \texttt{Suite~III}, trailing \texttt{S4-T0} at $15.26\%$ (Table~\ref{tab:cohort_b_stationary}). On low-friction domains (Fig.~\ref{fig:oracle_probes}(a)), zero-latent execution (\texttt{S2-Zero}) attains higher point completion than oracle \texttt{S2} on both domains, though both $95\%$ intervals span zero and their $(H, U)$ decompositions differ by terrain. On \texttt{B\_ood}, \texttt{S2-Zero} $-$ \texttt{S2} is $+3.42\pp$ ($[-1.66, +8.20]$; $86.13\%$ vs.\ $82.71\%$), driven primarily by lower post-support absorption $\Delta U = -2.34\pp$ ($7.91\% \to 5.57\%$) alongside $\Delta H = +1.07\pp$ ($90.63\% \to 91.70\%$). This aligns directionally with the $16$-source development \texttt{B\_ood} envelope sweep, where loosening the cap from $1.0 \to 1.5 \to 2.0$ lowers strict completion ($85.16\% \to 83.59\% \to 81.35\%$) while raising $U$ ($6.25\% \to 7.42\% \to 8.79\%$), consistent with extrapolative friction conditioning inducing post-support landing instability. On \texttt{B\_stair\_ice}, \texttt{S2-Zero} $-$ \texttt{S2} is $+4.30\pp$ ($[-3.32, +12.50]$; $36.52\%$ vs.\ $32.23\%$), arising instead because a substantial gain in top-platform support $\Delta H = +5.57\pp$ ($34.38\% \to 39.94\%$, $+57$ supports) outweighs a slight increase in post-support absorption $\Delta U = +1.27\pp$ ($2.15\% \to 3.42\%$, $+13$ absorptions, net $+44$ completions).

\subsection{Mechanistic Probes \texttt{O1} and \texttt{O2}: Filter Gating vs.\ Finite-Grid Response Surface}
\label{sec:probes_o1_o2}

To determine why twelve-episode cross-episode filtering (\texttt{P2} $= +0.05\pp$) did not raise \texttt{Suite~III} completion, two targeted probes decouple estimator accuracy from frozen-policy capacity (Fig.~\ref{fig:oracle_probes}(b)). First, \textbf{Probe~\texttt{O1}} (evaluated across all $16$ sources, $8{,}192$ query rollouts on \texttt{Suite~III}) removes innovation gating from \texttt{S4-T1-Cross}. Ungated updates degrade four-dimensional estimation error on \texttt{A\_heavy32} from $0.803$ to $1.045$ and on \texttt{AB\_compound} from $0.826$ to $0.926$ (while leaving \texttt{B\_stair\_ice} essentially unchanged at $0.527$ vs.\ $0.530$), yet alter \texttt{Suite~III} strict completion by only $+0.39\pp$ ($[-1.23, +2.01]$). Innovation gating thus protects state estimation without bottlenecking closed-loop completion.

Second, \textbf{Probe~\texttt{O2}} (evaluated on the matched first $8$ sources) evaluates $45$ fixed static control coordinates from $\{0, 0.75, 1.5\} \times \{0\} \times \{-1.5, -0.75, 0, 0.75, 1.5\} \times \{0, 0.5, 1\}$ fed directly into the frozen \texttt{S2} actor without re-applying $\Tenv$, sweeping $64$ development poses per source and domain ($8 \times 64 \times 45 = 23{,}040$ development evaluations covering $512$ development poses per domain) to select the highest-scoring constant coordinate per source and domain before testing on the independent held-out query roster ($1{,}024$ episodes per domain). This search lifts \texttt{Suite~III} completion modestly from $14.45\%$ (eight-source \texttt{S2}) to $17.36\%$ ($+2.91\pp$, $[+0.24, +6.10]$): \texttt{A\_heavy32} reaches $25.10\%$, \texttt{B\_stair\_ice} reaches $37.79\%$, and \texttt{AB\_compound} reaches $6.54\%$, whereas \texttt{K\_weak\_motor} achieves only $1/23{,}040$ across the full development grid, $1/512$ ($0.20\%$) at the selected point, and $0/1{,}024$ ($0.00\%$) on query. Although restricted to this discrete $45$-point static grid, the probe shows that static latent inputs alone cannot unlock severe shifts on a frozen policy.

\subsection{Non-Stationary Bidirectional Regime Switching Across All Sixteen Sources}
\label{sec:switching}

Because stationary cross-episode accumulation caused $-3.52\pp$ negative transfer when returning to nominal stairs, we evaluate all sixteen sources under a $24$-episode bidirectional non-stationary switching protocol: \textbf{Forward (\texttt{F})} transitions from \texttt{A\_heavy32} (Episodes $1$--$8$) $\to$ \texttt{DryHigh} (Episodes $9$--$16$) $\to$ \texttt{B\_stair\_ice} (Episodes $17$--$24$), and \textbf{Reverse (\texttt{R})} runs \texttt{B\_stair\_ice} $\to$ \texttt{DryHigh} $\to$ \texttt{A\_heavy32}, accompanied by stationary controls (\texttt{S\_heavy}, \texttt{S\_ice}). Query rollouts evaluate carried posteriors at eight switching milestones ($n \in \{9, 10, 12, 16, 17, 18, 20, 24\}$) in each direction ($16$ switching query points total, plus $4$ stationary checkpoints).

Fig.~\ref{fig:switching} and Table~\ref{tab:switching_summary} separate rapid estimation recovery from bounded closed-loop completion. On estimation accuracy, \texttt{S4-T1-RW} strictly lowers both raw and control-envelope $z$-RMSE relative to cumulative \texttt{S4-T1-Cross} at all $16/16$ switching query points (by $19.7\%$ to $70.2\%$ on raw $z$-RMSE) with zero numerical solve failures. Immediately after unloading (\texttt{F}, Episode~$9$), raw $z$-RMSE drops $70.2\%$ from $0.903$ to $0.269$; immediately after reloading (\texttt{R}, Episode~$17$), it drops $52.7\%$ from $1.593$ to $0.754$. The random-walk filter also improves stationary heavy tracking ($0.816 \to 0.755$) and outperforms scalar forgetting on $12/16$ switching points. By contrast, memoryless \texttt{S4-T0} achieves lower single-block raw error than \texttt{S4-T1-RW} on $12/16$ post-switch nodes (\texttt{RW} is lower on the $4/16$ icy-switch nodes \texttt{F} Episodes~$17$--$24$), positioning \texttt{S4-T1-RW}'s core contribution specifically as eliminating stale-precision lockup inside recursive cumulative filtering. On closed-loop completion, unloading yields a modest $+2.34\pp$ point gain at \texttt{F}, Episode~$9$ ($95\%$ CI $[+0.00, +5.03]$; $95.51\%$ vs.\ $93.16\%$) and $+1.95\pp$ ($[-0.05, +4.20]$) at Episode~$12$, while every switching milestone's $95\%$ CI for \texttt{RW} $-$ \texttt{Cross} includes or touches zero. Once a policy's frozen response surface saturates around $25\%$ (\texttt{A\_heavy32}) and $31\%$ (\texttt{B\_stair\_ice}), cutting recursive estimation error in half cannot raise closed-loop completion without modifying either the actuator control loop or the policy weights themselves.

\section{Actuation-Level Tracking Compensation and Low-Rank Online Plasticity (Cohort~B)}
\label{sec:lead_plasticity}

Section~\ref{sec:dynamics_id} showed that once a physical perturbation falls outside the frozen policy's effective control manifold, particularly under $0.70\times K_p$ motor weakness and compound heavy-icy stairs, reducing four-dimensional latent estimation error does not unlock strict completion. We now compare two distinct interventions beyond frozen dynamics identification on the matched first eight Cohort~B sources ($s_{10}$--$s_{17}$): actuation-level joint tracking-error lead compensation, and $200$-episode low-rank online reinforcement learning with credit-assignment and nominal-anchoring ablations.

\begin{figure*}[t]
\centering
\includegraphics[width=\textwidth]{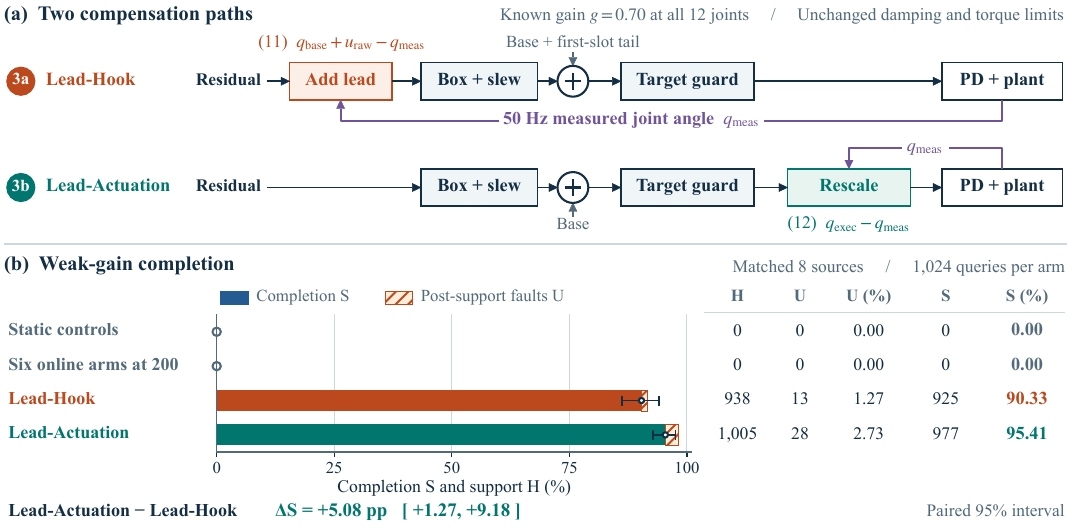}
\caption{Known-gain compensation with frozen \texttt{S2} at $z=\mathbf{0}$. (a) Lead-Hook acts before projection and retains a first-slot decay tail. Lead-Actuation rescales the guarded target with no second guard. Each path uses its own measured joint angles at 50~Hz. (b) Solid bars show completion $S$ with 95\% intervals. Hatched caps add faults $U$ to give support $H$. Static controls are \texttt{S2-Zero}, \texttt{S4-T0} and the selected O2 input. Counts are per arm.}
\label{fig:weak_motor}
\end{figure*}

\subsection{Probe \texttt{O3}: Weak-Motor Tracking-Error Lead Compensation}
\label{sec:probe_o3}

Under \texttt{K\_weak\_motor}, every joint's proportional stiffness drops uniformly to $g K_p$ with $g = 0.70$ while damping $K_d$ and physical torque saturation limits $\tau_{\max} = (50, 50, 75)\,\mathrm{N{\cdot}m}$ remain unchanged. Because the $50\,$Hz base policy and $C = 5, E = 2$ residual chunk command desired joint positions $q_{\mathrm{cmd},t}$, reducing $K_p$ by $30\%$ directly weakens steady-state support torque and introduces severe stance sag before the robot clears the first two risers. Across all sixteen-source stationary identification tiers (\texttt{S1}, \texttt{S2}, \texttt{S4-T0}, \texttt{S4-T1-Cross12}: $0/2{,}048$) and matched eight-source probes (\texttt{O2} $45$-point static grid and \texttt{O3} zero-lead reference: $0/1{,}024$), \texttt{K\_weak\_motor} strict completion on the held-out query roster is identically $0.00\%$.

Assuming a known gain factor $g = 0.70$ and $50\,$Hz joint tracking-error feedback, Probe~\texttt{O3} evaluates the frozen teacher \texttt{S2} at zero latent input ($z = \mathbf{0}$) on the matched first $8$ sources ($1{,}024$ query rollouts per arm) across two control entry points (Fig.~\ref{fig:weak_motor}(a)). At the pre-guard residual hook, \textbf{\texttt{Lead-Hook}} adds a proportional lead term
\begin{equation}
\Delta u_{\mathrm{lead},t} = \frac{1 - g}{g}\left(q_{\mathrm{base},t} + u_{\mathrm{raw},t} - q_{\mathrm{meas},t}\right),
\label{eq:lead_v2}
\end{equation}
where $u_{\mathrm{raw},t}$ already incorporates the actor head's $\tanh$ squashing, and \texttt{Lead-Hook} adds the linear tracking term $\Delta u_{\mathrm{lead},t}$ and hard-clamps the sum $u_{\mathrm{raw},t} + \Delta u_{\mathrm{lead},t}$ directly against sequential per-slot slew $(60, 150, 150)\mrad/\text{slot}$ and amplitude $\pm(120, 300, 300)\mrad$ bounds without a second $\tanh$, overlays it onto $q_{\mathrm{base},t}$, and passes a zero action tensor into the environment step. Because the environment still runs \texttt{project\_full\_box}$(0, p)$ relative to the preceding block's residual $p$, slot~$0$ of each two-slot block inherits a one-slot historical slew-decay tail $\operatorname{sgn}(p)\max(|p| - \bm{\Delta}_{\max}, 0)$ (vanishing on slot~$1$, so slot-$0$ pre-outer-guard offset can reach up to $1.5\,\bm{\rho}$), after which targets pass through the shared outer joint-target safety guard and physical torque limits $\tau_{\max} = (50, 50, 75)\,\mathrm{N{\cdot}m}$. At the post-guard actuator boundary, \textbf{\texttt{Lead-Actuation}} evaluates the same frozen \texttt{S2} ($z = \mathbf{0}$) controller and applies gain-inverse position scaling \emph{after} the residual and outer target guardrails,
\begin{equation}
q_{\mathrm{cmd},t}^{\mathrm{act}} = q_{\mathrm{meas},t} + \frac{q_{\mathrm{exec},t} - q_{\mathrm{meas},t}}{g},
\label{eq:lead_act}
\end{equation}
remaining subject to the physical joint torque limits $\tau_{\max} = (50, 50, 75)\,\mathrm{N{\cdot}m}$.

\begin{table}[t]
\centering
\caption{Weak-motor outcomes on eight matched sources}
\label{tab:weak_motor}
\fontsize{8.15pt}{9.45pt}\selectfont
\setlength{\tabcolsep}{1.7pt}\renewcommand{\arraystretch}{1.04}
\begin{tabular*}{\linewidth}{@{\extracolsep{\fill}}lrrrrrc@{}}
\toprule
Method & $n$ & $H$ & $U$ & $S$ & $S$ (\%) & 95\% CI (\%) \\
\midrule
S2-Zero & --- & 0 & 0 & 0 & 0.00 & --- \\
S4-T0 & --- & 0 & 0 & 0 & 0.00 & --- \\
O2 grid & --- & 0 & 0 & 0 & 0.00 & --- \\
T2-Frozen & 200 & 0 & 0 & 0 & 0.00 & --- \\
Six online arms & 200 & 0 & 0 & 0 & 0.00 & --- \\
\midrule
Lead-Hook & --- & 938 & 13 & 925 & 90.33 & $[86.13, 94.04]$ \\
Lead-Actuation & --- & 1,005 & 28 & 977 & 95.41 & $[92.77, 97.56]$ \\
\bottomrule
\end{tabular*}
\par\vspace{2.2pt}\noindent\parbox{\linewidth}{\fontsize{7.65pt}{8.8pt}\selectfont\raggedright Counts per arm in 1,024 trials. Dashes denote static tests in $n$ or omitted intervals for zero counts. For known $g=0.70$, post- minus pre-guard completion differs by $+5.08$\, $[+1.27, +9.18]$ pp (paired 95\% CI). Table~\ref{tab:app_clusters} checks the cluster choice.}
\end{table}

\begin{figure*}[t]
\centering
\includegraphics[width=\textwidth]{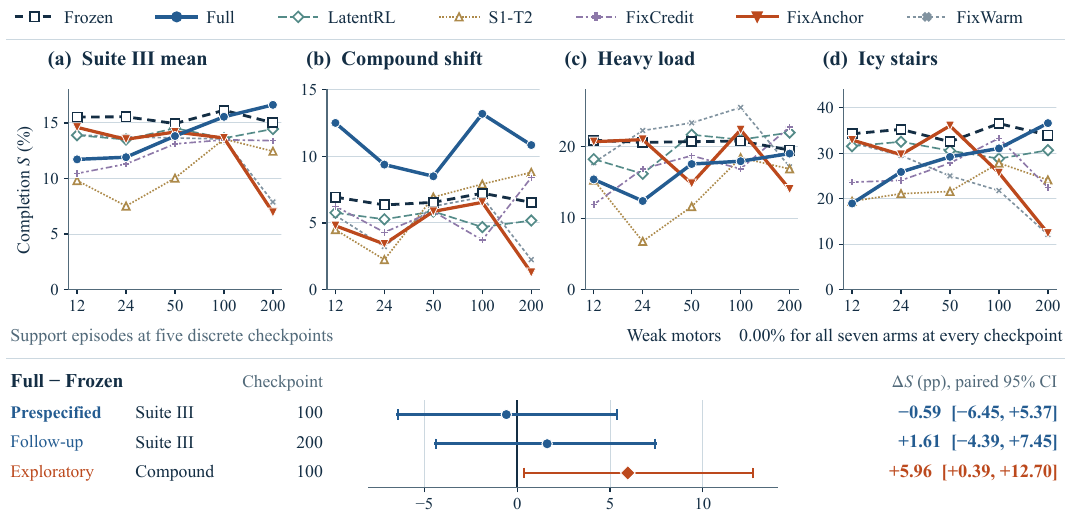}
\caption{Online adaptation on eight matched sources. Panels show (a) the four-domain \texttt{Suite~III} mean and (b)--(d) the three domains with nonzero completion. Checkpoints are equally spaced for display. All seven arms score $0.00\%$ with weak motors. The paired \texttt{Full}$-$\texttt{Frozen} contrasts distinguish the prespecified 100-episode suite comparison from the 200-episode follow-up and the exploratory 100-episode result on the compound shift. Both suite-level 95\% intervals include zero.}
\label{fig:t2_curves}
\end{figure*}

Fig.~\ref{fig:weak_motor}(b) and Table~\ref{tab:weak_motor} quantify the resulting control-layer separation. Every frozen identification baseline (including \texttt{T2-Frozen}) and all six $200$-episode online RL arms---one latent-only online RL arm (\texttt{T2-LatentRL}) and five low-rank weight-adaptation arms (\texttt{T2-Full}, \texttt{T2-FixCredit}, \texttt{T2-FixAnchor}, \texttt{T2-FixWarm}, and \texttt{S1-T2})---remain at $0.00\%$ strict completion and $0.00\%$ top-platform support ($H = S = 0.00\%$) on \texttt{K\_weak\_motor}. Conversely, pre-guard residual-hook \texttt{Lead-Hook} achieves $90.33\%$ strict completion ($95\%$ CI $[86.13, 94.04]$; $H = 91.60\%$, $U = 1.27\%$), and post-guard \texttt{Lead-Actuation} reaches $95.41\%$ ($[92.77, 97.56]$; $H = 98.14\%$, $U = 2.73\%$). Their paired difference of $+5.08\pp$ ($[+1.27, +9.18]$) reflects the combined authority gap between pre-guard residual-hook clamping (with its slot-$0$ decay tail and outer target guard) and post-guard actuator-boundary scaling. Because physical torque limits $\tau_{\max}$ remain unchanged and never prevent $95.41\%$ stair completion, weak-motor failure is strictly a low-level servo-gain tracking bottleneck: outer-loop reward optimization over $200$ episodes cannot discover proportional tracking-error inversion from sparse collapse feedback, whereas direct actuation-level feedback resolves it immediately when gain degradation is known in these experiments~\cite{lyu2026adapt,haack2025mass}. Both lead controllers receive the known gain factor $g = 0.70$ outside $e \in \R^4$ with unchanged physical peak torque $\tau_{\max}$, and \texttt{Lead-Actuation} additionally exercises post-guard target-modification authority, so Probe~\texttt{O3} quantifies recovery specifically under that access condition.

\begin{table*}[t]
\centering
\caption{Target and reset nominal outcomes after 200 episodes on eight matched sources}
\label{tab:t2_repair}
\fontsize{8.5pt}{9.80pt}\selectfont
\setlength{\tabcolsep}{2.6pt}\renewcommand{\arraystretch}{1.04}
\begin{tabular*}{\linewidth}{@{\extracolsep{\fill}}lrrrrrrrrc@{}}
\toprule
 &  & \multicolumn{3}{c}{Suite III (\%)} & \multicolumn{3}{c}{Reset nominal (\%)} & \multicolumn{2}{c}{Nominal BWT (pp)} \\
\cmidrule(lr){3-5}\cmidrule(lr){6-8}\cmidrule(lr){9-10}
Arm & Parameters & $H$ & $U$ & $S$ & $H$ & $U$ & $S$ & Estimate & 95\% CI \\
\midrule
T2-Frozen & 0 & 17.21 & 2.20 & 15.01 & 99.27 & 1.81 & 97.46 & $-0.49$ & $[-2.39, +1.34]$ \\
T2-LatentRL & 4 & 16.36 & 1.90 & 14.45 & 98.97 & 1.83 & 97.14 & $-0.81$ & $[-2.54, +0.93]$ \\
S1-T2 & 5,456 & 13.09 & 0.63 & 12.45 & 96.92 & 6.74 & 90.19 & $-7.18$ & $[-9.84, -4.61]$ \\
\addlinespace[2.1pt]
T2-Full & 5,460 & 17.14 & 0.51 & 16.63 & 96.73 & 9.57 & 87.16 & $-10.79$ & $[-17.53, -5.27]$ \\
T2-FixCredit & 5,460 & 13.94 & 0.54 & 13.40 & 96.63 & 8.33 & 88.31 & $-9.64$ & $[-13.21, -5.74]$ \\
T2-FixAnchor & 5,460 & 7.30 & 0.37 & 6.93 & 99.34 & 1.34 & 98.00 & $+0.05$ & $[-1.46, +1.88]$ \\
T2-FixWarm & 5,460 & 8.13 & 0.24 & 7.89 & 99.41 & 0.93 & 98.49 & $+0.54$ & $[-1.10, +2.59]$ \\
\bottomrule
\end{tabular*}
\par\vspace{2.2pt}\noindent\parbox{\linewidth}{\fontsize{7.65pt}{8.8pt}\selectfont\raggedright BWT compares reset nominal completion with matched S4-T0 (97.95\%) or S1 (97.36\% for S1-T2). The prespecified Full $-$ Frozen comparison on Suite III is $-0.59$\, $[-6.45, +5.37]$ pp at $n=100$. The follow-up at $n=200$ gives $+1.61$\, $[-4.39, +7.45]$ pp. The single-domain compound result at $n=100$, $+5.96$\, $[+0.39, +12.70]$ pp, is exploratory. Intervals use paired 95\% resampling. See Table~\ref{tab:app_t2_full} for earlier checkpoints.}
\end{table*}

\subsection{Two-Hundred-Episode Low-Rank Online Adaptation and Three-Step Diagnostic Ablation}
\label{sec:t2_online}

On severe mass and friction shifts (\texttt{A\_heavy32}, \texttt{B\_stair\_ice}, \texttt{AB\_compound}), actuation-level stiffness scaling does not apply because the motor servo gain is nominal ($g = 1.0$) and the frozen response surface itself caps completion around $15\%$ on \texttt{Suite~III}. We therefore test whether $200$ episodes of online RL with low-rank parameter updates~\cite{hu2022lora,hu2025rtr} can expand the policy's physical capability while preserving nominal stair competence.

All online arms start from the identical eight Cohort~B sources ($s_{10}$--$s_{17}$); each (source, domain) learner runs $200$ support episodes scheduled round-robin across up to $8$ parallel world replicas sharing one policy parameter vector, one online \texttt{T1} posterior, and one one-block ($m \le 2$ slots, $0.04\,$s) TD replay ring over cumulative milestones $n \in \{12, 24, 50, 100, 200\}$, updated with warm-started twin structured critics (\texttt{StructuralQ}) and $K = 8$ \texttt{Candidate-AWR} actor regression. To bound parameter capacity, rank-$8$ LoRA adapters attach to the actor input encoder (\texttt{encoder.0.weight}) and output heads (\texttt{heads.weight}), yielding $5{,}456$ trainable policy parameters in unconditioned \texttt{S1-T2} and $5{,}460$ parameters (rank-$8$ LoRA plus a $4$-dimensional online latent offset $\Delta z$) in the conditioned weight-updating arms. We compare seven arms across the four \texttt{Suite~III} domains and reset-context nominal retention (\texttt{Nominal-All} resets the \texttt{T1} posterior at each evaluation episode start with $\Delta z = \mathbf{0}$ while running normal intra-episode \texttt{T1} filtering):

\begin{figure*}[t]
\centering
\includegraphics[width=\textwidth]{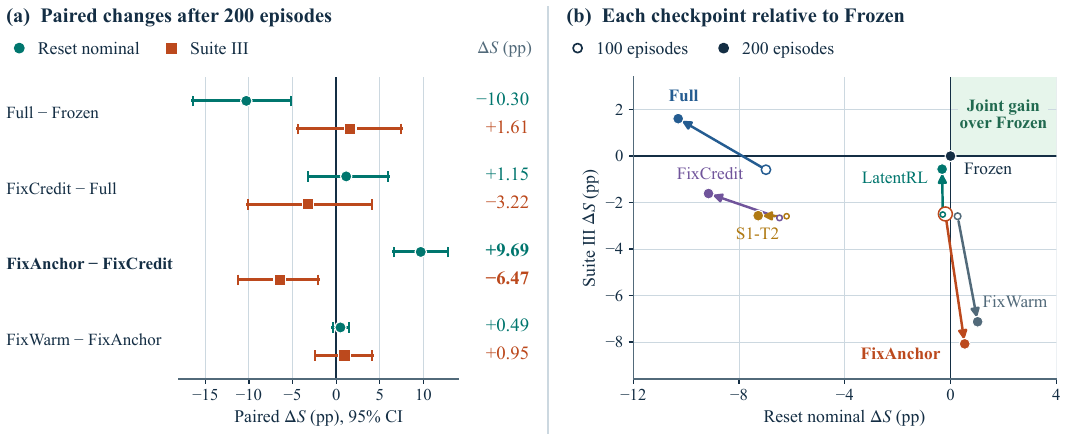}
\caption{Nominal retention and target adaptation across eight matched sources. (a) Each row compares two arms at 200 episodes. Relative to \texttt{FixCredit}, the joint \texttt{FixAnchor} intervention raises reset nominal completion by $+9.69\pp$ and lowers \texttt{Suite~III} completion by $-6.47\pp$. Bars give paired 95\% intervals. (b) Both axes subtract \texttt{T2-Frozen} at the same checkpoint. Arrows link 100 to 200 episodes. Nested circles separate the FixAnchor and LatentRL starts. None of the six tested learning arms enters the shaded joint-gain quadrant at either checkpoint.}
\label{fig:scissors}
\end{figure*}

\begin{itemize}[leftmargin=*,itemsep=1.5pt]
\item \textbf{\texttt{T2-Frozen}} ($0$ trainable policy parameters): Frozen \texttt{S2} actor weights driven by the same online \texttt{T1} recursive physical-response update rule and support schedule; each conditioned arm (\texttt{T2-Frozen} and the conditioned \texttt{T2} learners) maintains its own \texttt{T1} posterior independently along its closed-loop trajectory, whereas \texttt{S1-T2} uses no \texttt{T1} filter.
\item \textbf{\texttt{T2-LatentRL}} ($4$ trainable parameters): Optimizes only the four-dimensional latent offset $\Delta z$ via online RL while keeping all network weights frozen.
\item \textbf{\texttt{T2-Full}} ($5{,}460$ parameters, nominal distillation weight $0.01$): Baseline lightly anchored rank-$8$ LoRA + $\Delta z$ online RL with light nominal replay distillation.
\item \textbf{\texttt{S1-T2}} ($5{,}456$ parameters): Unconditioned \texttt{S1} source updated with the identical rank-$8$ LoRA schedule.
\item \textbf{\texttt{T2-FixCredit}} (Step~1 ablation): Repairs single-slot absorbing transition accounting in the one-block ($m \le 2$ slots, $0.04\,$s) TD buffer so that terminal blocks ending after one slot (\texttt{slots\_used == 1}) are retained with $\mathbf{1}_{\mathrm{boot}} = 0$ rather than dropped ($1{,}181$ single-slot absorbing blocks accumulated across all $32$ source--domain learners and $7$ logged milestones).
\item \textbf{\texttt{T2-FixAnchor}} (Step~2 joint ablation): Retains the credit fix ($1{,}217$ single-slot absorbing blocks across all $32$ learners and $7$ milestones) on Cohort~B's $316\,$D-state ($234\,$D observation, $70\,$D preview, $12\,$D previous residual) plus $4\,$D-latent \texttt{StructuralActor} (\texttt{encoder.0} input $238\,$D) and enables a three-subterm joint nominal anchor (\texttt{zero\_offset\_anchor = True}). First, it raises nominal replay distillation weight \texttt{distill} $25\times$ from $0.01$ to $0.25$ and strips the online-learned $4\,$D latent offset during nominal anchor evaluation ($\Delta z = \mathbf{0}$), applying only the LoRA weight delta to nominal states. Second, it recomputes both the frozen teacher (\texttt{correction = None}) and the LoRA student live in \texttt{float32} on identical unpacked inputs from even-sized \texttt{src\_calib} batches under a $50/50$ latent split (stored student $z$ on the first half, $z = \mathbf{0}$ on the second) rather than regressing toward cached half-precision targets; we therefore report \texttt{FixAnchor} strictly as a joint nominal-anchor intervention.
\item \textbf{\texttt{T2-FixWarm}} (Step~3 ablation): Adds extended critic warmup (\texttt{warmup\_q = 1,000}, $1{,}213$ single-slot absorbing blocks) atop \texttt{T2-FixAnchor} to test whether slower critic-to-actor handoff recovers target plasticity under the strong nominal anchor.
\end{itemize}

\begin{table*}[t]
\centering
\caption{Engineering decisions, required inputs and limits of the simulation evidence}
\label{tab:decision_matrix}
\fontsize{8.3pt}{9.60pt}\selectfont
\setlength{\tabcolsep}{3.0pt}\renewcommand{\arraystretch}{1.06}
\begin{tabular*}{\linewidth}{@{\extracolsep{\fill}}>{\raggedright\arraybackslash}p{0.151\linewidth}>{\raggedright\arraybackslash}p{0.249\linewidth}>{\raggedright\arraybackslash}p{0.293\linewidth}>{\raggedright\arraybackslash}p{0.253\linewidth}@{}}
\toprule
\textbf{Test condition} & \textbf{Intervention and inputs} & \textbf{Observed contrast in completion (pp)} & \textbf{Limit on interpretation} \\
\midrule
Unseen stairs\newline A, 8 sources & Struct-AWR on a 50\,Hz base with a height scan and proprioception. & Autonomous, $K=1$ versus Frozen-Base, $+30.57$\, $[+21.19, +39.84]$. & The full recipe changes. The interval for structure alone within AWR includes zero. \\
\addlinespace[2.1pt]
Handover\newline A, 8 sources & Select the first block from pre-action features at 0.40\,m. & Held-out selection versus the source block, averaged over both continuations, $-0.98$\, $[-4.88, +3.13]$. & Selection with hindsight has access to outcomes unavailable at handover. \\
\midrule
Offset load\newline B, 8 sources & Test the learned context against matched history on offset loads. & S4-T0 $-$ S3-Matched, $+15.14$\, $[+2.25, +28.13]$. & The 16-source primary comparison uses S1 and both Suite II domains. Its interval spans zero. \\
\addlinespace[2.1pt]
Low friction\newline B, 8 sources & Compare zero input with true physical coordinates in S2. & Zero $-$ S2 on low friction, $+3.42$\, $[-1.66, +8.20]$. On icy stairs, $+4.30$\, $[-3.32, +12.50]$. & Support rises in both domains. Later faults fall only in the first. Neither interval excludes zero. \\
\midrule
Switch to dry\newline B, 16 sources & Use a random-walk filter with measured state increments. & Forward episode 9, DryHigh. RW $-$ Cross, $+2.34$\, $[+0.00, +5.03]$. & RW lowers raw error versus Cross at all 16 switch queries. Every completion interval includes zero. \\
\addlinespace[2.1pt]
Return to nominal\newline B, 16 sources & Evaluate Nominal-All with an unreset heavy-load posterior. & Cross12 $-$ S4-T0, $-3.52$\, $[-7.86, -0.20]$. & This separate carryover test had no RW arm. The DryHigh result cannot establish recovery here. \\
\midrule
Weak motors\newline B, 8 sources & Known $g=0.70$ on all 12 joints and live 50\,Hz tracking error. & 90.33\% (Lead-Hook) and 95.41\% (Lead-Actuation) vs.\ 0.00\% (frozen \& 6 online RL arms). Actuation $-$ Hook, $+5.08$\, $[+1.27, +9.18]$. & The post-guard path can override the guarded target. Both arms use the true gain. \\
\addlinespace[2.1pt]
Suite III\newline B, 8 sources & Adapt rank-8 weights and the context offset for 200 episodes. & Full $-$ Frozen on target, $+1.61$\, $[-4.39, +7.45]$. & Reset nominal, Full $-$ Frozen at the same checkpoint, $-10.30$\, $[-16.46, -5.22]$. \\
\addlinespace[2.1pt]
Retention\newline B, 8 sources & Joint three-subterm nominal anchor (FixAnchor vs.\ FixCredit at $n=200$). & FixAnchor $-$ FixCredit on target, $-6.47$\, $[-11.21, -2.08]$. & The same comparison on reset nominal gives $+9.69$\, $[+6.62, +12.79]$. \\
\bottomrule
\end{tabular*}
\par\vspace{2.2pt}\noindent\parbox{\linewidth}{\fontsize{7.65pt}{8.8pt}\selectfont\raggedright Brackets show paired 95\% intervals for each specified contrast. The two primary suite comparisons use 97.5\% intervals in Table~\ref{tab:cohort_b_stationary}.}
\end{table*}

The online trajectories in Figs.~\ref{fig:t2_curves}--\ref{fig:scissors} and Table~\ref{tab:t2_repair} expose a pronounced trade-off between target plasticity and nominal retention. On pooled \texttt{Suite~III}, \texttt{T2-Full} suffers an initial adaptation dip at $n = 12$ ($-3.81\pp$ $[-7.54, -0.51]$ vs.\ \texttt{T2-Frozen}), reaches a prespecified $n = 100$ contrast of \texttt{M4} $= -0.59\pp$ ($[-6.45, +5.37]$; $15.55\%$ vs.\ $16.14\%$), and rises modestly to $+1.61\pp$ ($[-4.39, +7.45]$; $16.63\%$ vs.\ $15.01\%$) at $n = 200$. Within \texttt{Suite~III}, \texttt{T2-Full} exhibits an exploratory gain on \texttt{AB\_compound} at $n = 100$ ($+5.96\pp$ $[+0.39, +12.70]$, $13.18\%$ vs.\ $7.23\%$; $10.84\%$ at $n = 200$), while \texttt{T2-LatentRL} preserves nominal retention ($97.14\%$) without improving target completion ($14.45\%$). That exploratory target plasticity comes at a heavy continual-learning cost: reset-context \texttt{Nominal-All} falls to $90.75\%$ at $n = 100$ (backward transfer $-7.20\pp$ $[-14.48, -2.34]$ relative to matched eight-source \texttt{S4-T0} at $97.95\%$) and $87.16\%$ at $n = 200$ (BWT $-10.79\pp$ $[-17.53, -5.27]$ vs.\ \texttt{S4-T0}; $-10.30\pp$ $[-16.46, -5.22]$ vs.\ same-$n$ \texttt{T2-Frozen}), driven largely by a fivefold jump in top-platform post-support absorption $U$ ($1.81\% \to 9.57\%$). Unconditioned \texttt{S1-T2} suffers parallel forgetting ($90.19\%$, BWT $-7.18\pp$ $[-9.84, -4.61]$ relative to matched eight-source \texttt{S1} at $97.36\%$) at lower target completion ($12.45\%$).

In the first repair step (\texttt{T2-FixCredit}), retaining all $1{,}181$ single-slot absorbing blocks in the one-block TD buffer did not eliminate nominal forgetting ($88.31\%$, BWT $-9.64\pp$ $[-13.21, -5.74]$) and left \texttt{Suite~III} completion essentially unchanged ($13.40\%$, $-3.22\pp$ $[-10.16, +4.08]$ vs.\ \texttt{T2-Full}). Exact update-clock telemetry confirms strict algebraic closure across every arm ($q_{\mathrm{steps}} = 2(\text{cumulative TD} - \text{prefix})$, zero solve errors; Appendix~\ref{app:t2_clocks}).

By contrast, enabling the three-subterm joint nominal anchor in Step~2 (\texttt{T2-FixAnchor}) produces two opposite, statistically decisive shifts simultaneously (Fig.~\ref{fig:scissors}(a)). Early at $n = 12$, it eliminates the early drop relative to \texttt{FixCredit} ($+4.15\pp$ $[+0.63, +7.93]$, lifting \texttt{Suite~III} from $10.45\%$ to $14.60\%$; $-0.93\pp$ $[-4.25, +2.32]$ vs.\ \texttt{T2-Frozen}). By $n = 200$, it restores reset-context \texttt{Nominal-All} from $88.31\%$ to $98.00\%$ ($+9.69\pp$ $[+6.62, +12.79]$; BWT $+0.05\pp$ $[-1.46, +1.88]$), collapsing nominal $U$ from $8.33\%$ to $1.34\%$. On the exact same shared low-rank backbone, however, target \texttt{Suite~III} completion drops from $13.40\%$ down to $6.93\%$ ($-6.47\pp$ $[-11.21, -2.08]$ vs.\ \texttt{FixCredit}; $-8.08\pp$ $[-12.79, -3.47]$ vs.\ \texttt{T2-Frozen}), erasing the \texttt{AB\_compound} gain ($-7.13\pp$ $[-14.55, -1.27]$, $8.40\% \to 1.27\%$) and depressing \texttt{B\_stair\_ice} ($22.46\% \to 12.40\%$). In Step~3 (\texttt{T2-FixWarm}), extending critic warmup to $1{,}000$ updates keeps nominal retention near ceiling ($98.49\%$, BWT $+0.54\pp$) and did not yield a clear recovery in target completion ($+0.95\pp$ $[-2.42, +4.15]$, $6.93\% \to 7.89\%$). Plotting all six online learning arms from $n = 100$ to $n = 200$ relative to same-$n$ \texttt{T2-Frozen} (Fig.~\ref{fig:scissors}(b)) illustrates the shared-backbone constraint directly: single-backbone low-rank policies either drift leftward into nominal forgetting under light anchoring (\texttt{Full}, \texttt{FixCredit}, \texttt{S1-T2}) or drop downward into target suppression under strong anchoring (\texttt{FixAnchor}, \texttt{FixWarm}), leaving strict Quadrant~I above \texttt{T2-Frozen} vacant~\cite{dohare2024plasticity,kirkpatrick2017ewc,rolnick2019clear}.

\section{Synthesis, Deployment Breakpoints, and Conclusion}
\label{sec:synthesis}

\subsection{Unified Adaptation Decision Matrix Across Four Mechanisms}
\label{sec:decision_matrix}

Synthesizing all $1.8$ million+ rollouts across Cohorts~A and~B yields a concrete engineering map matching physical failure modes to adaptation mechanisms, retention costs, and telemetry prerequisites (Table~\ref{tab:decision_matrix}). Across our full experimental suite, adaptation effectiveness hinges on aligning the intervention with the control layer where the physical perturbation acts.

Selection and state identification work best strictly within the capabilities already encoded in the frozen policy. Even when early-action sensitivity is large in hindsight ($+19.34$ to $+20.12\pp$ on the same world-row layout), the winning first block depends closely on the downstream continuation policy ($+6.81\pp$ matched-minus-swapped gap), fails to transfer causally across unseen geometries ($-0.98\pp$ LOGO), and loses leverage once post-support ties exceed $93\%$. Likewise, explicit four-dimensional conditioning outperforms pure history on moderate load shifts ($+15.14\pp$ on \texttt{A\_ood}) and uses signed roll moments causally ($+7.32\pp$), while random-walk covariance filtering ($q^* = 0.0001$) lowers estimation error relative to cumulative filtering across all $16/16$ bidirectional switching milestones ($19.7\%$--$70.2\%$, zero solve failures; lower than memoryless \texttt{S4-T0} on $4/16$). Yet once perturbations move beyond the training box, estimation accuracy decouples from climbing completion: frozen oracle conditioning saturates at $14.43\%$ on \texttt{Suite~III}, zero-latent execution yields higher point completion on low-friction domains ($+3.42\pp$ on \texttt{B\_ood} via $\Delta U = -2.34\pp$ and $+4.30\pp$ on \texttt{B\_stair\_ice} via $\Delta H = +5.57\pp$, both CIs spanning zero), and $45$-point static latent search peaks at $17.36\%$.

Closing perturbations outside the frozen manifold requires matching the actuator or weight-update mechanism to the fault. Under a $30\%$ drop in proportional motor stiffness, every frozen identifier and all six $200$-episode online RL arms stay trapped at $0.00\%$, whereas known-gain tracking-error lead compensation restores $90.33\%$ strict completion via pre-guard residual-hook lead and $95.41\%$ via post-guard actuation lead. For severe mass and friction shifts where motor gains remain nominal, single-backbone online RL faces a hard plasticity--retention constraint across both $24$-episode protected sidecars (Cohort~A: mean retention changes confined to $-1.39$ to $-0.51\pp$ at $n = 24$, target effects unresolved inside $\pm 5.51$--$6.00\pp$ at $n = 12$) and $200$-episode rank-$8$ LoRA adapters (Cohort~B: strengthening the joint nominal anchor restores retention from $88.31\%$ to $98.00\%$ while cutting target completion from $13.40\%$ to $6.93\%$). Overcoming this single-backbone scissors trade-off points toward context-routed modular policies or domain-gated mixture-of-experts heads rather than tighter global regularization on shared weights.

\subsection{Five Concrete Sim-to-Real Deployment Breakpoints}
\label{sec:breakpoints}

Although our study spans more than $1.8$ million closed-loop rollouts, every experiment executes in rigid-body MuJoCo-Warp simulation~\cite{todorov2012mujoco}. Translating these findings onto physical hardware must address five concrete sim-to-real breakpoints:
\begin{enumerate}[leftmargin=*,itemsep=1.5pt]
\item \textbf{Exteroceptive height-scan latency and step-edge noise:} Our base controller consumes noiseless yaw-aligned $17 \times 11$ height scans. Even in simulation, conditional onboard-ray calibration at the privileged $0.40\,$m trigger left $16.7\%$--$16.9\%$ of snapshots with $>12\,$mm spatial offset residuals ($0.86\times$ the $14\,$mm nominal single-block travel at $0.35\,$m/s, independent of sensor latency); real depth-camera latency, motion blur, and shiny riser reflections will amplify pre-contact timing variance.
\item \textbf{Unmodeled actuator thermal drift, backlash, and gear elasticity:} Probe~\texttt{O3} assumed a uniform, known scalar gain factor $g = 0.70$ applied across all twelve joints. Physical hardware exhibits per-joint temperature-dependent torque constant drop, transmission backlash, and communication delay where high-gain lead compensation can excite structural resonances unless low-pass filtered and coupled to an online per-joint gain estimator.
\item \textbf{Strict contact mechanics and deformable stair treads:} Rigid Coulomb friction in simulation omits rubber-pad viscoelastic compliance, localized wet-spot micro-slip, and compliant stair nosings, which may alter post-contact friction cues on the risers and shift the envelope-cap regime where low-friction conditioning reverses.
\item \textbf{Online safety supervision and episodic reset cost:} Transferring a $200$-episode online RL protocol to hardware requires fall protection and safe reset handling; in Cohort~B, each repair arm logged $1{,}181$--$1{,}217$ single-slot absorbing terminations across its $32$ source--domain learners ($6{,}400$ support episodes per arm).
\item \textbf{Unablated subterms in combined interventions:} Both Factor~Credit in Cohort~A~\eqref{eq:credit_delta} and \texttt{T2-FixAnchor} in Cohort~B (\texttt{distill = 0.25}, $\Delta z = \mathbf{0}$ on nominal anchor evaluation, and live \texttt{float32} $50/50$ $z / \mathbf{0}$ recomputation on \texttt{src\_calib}) were evaluated as combined interventions; isolating individual sub-component sensitivities remains important for hardware-in-the-loop tuning.
\end{enumerate}

\subsection{Conclusion}
\label{sec:conclusion}

Adapting an already strong receding-horizon quadruped stair policy depends less on generic algorithmic complexity than on matching each mechanism to the control layer where the physical fault acts while explicitly preserving nominal competence. Across two strictly separated cohorts exceeding $1.8$ million simulated rollouts, our results draw a sharp architectural boundary. Pre-contact selection and recursive physical-response filtering operate safely inside the pretrained response manifold, tracking abrupt payload and friction switches rapidly with eigendecomposed process noise, yet neither can expand a frozen policy beyond its trained stability envelope. Actuator gain degradation demands direct joint-space tracking feedback rather than outer-loop reward optimization. Finally, when severe shifts require weight plasticity, protecting nominal load-bearing safety on a single shared low-rank backbone suppresses target acquisition, motivating context-routed modular or mixture-of-experts adapters as a promising direction beyond single-backbone global anchoring.

\vspace{8pt}
\section*{Declaration of Generative AI and AI-Assisted Technologies in the Writing Process}
During the preparation of this work, \ifarxiv{the author}{the authors} used Claude, Gemini, and GPT-based assistants for language polishing, LaTeX formatting, and audit-script drafting. After using these tools, \ifarxiv{the author}{the authors} reviewed, verified, and edited all scientific claims, mathematical derivations, figures, tables, and numerical results against primary experimental logs and \ifarxiv{takes}{take} full responsibility for the content of the publication.

\ifarxiv{\vspace{24pt}}{}
\clearpage\def\BIBdecl{\setlength{\baselineskip}{8.80pt}\setlength{\itemsep}{0pt plus 2pt}}\IEEEtriggercmd{\par\pagebreak}\IEEEtriggeratref{25}

\bibliographystyle{IEEEtran}
\bibliography{references}

\clearpage
\appendices
\renewcommand{\theequation}{A.\arabic{equation}}
\setcounter{equation}{0}
\providecommand{\theHequation}{}
\renewcommand{\theHequation}{A.\arabic{equation}}
\renewcommand{\thefigure}{A\arabic{figure}}
\setcounter{figure}{0}
\providecommand{\theHfigure}{}
\renewcommand{\theHfigure}{A.\arabic{figure}}
\renewcommand{\thetable}{A.\Roman{table}}
\setcounter{table}{0}
\providecommand{\theHtable}{}
\renewcommand{\theHtable}{A.\arabic{table}}

\twocolumn[{%
\section{Cohort A Per-Source Ledgers, Reward Equations, and Exploratory Studies}
\label{app:cohort_a}
\vspace{2pt}
{\small This appendix compiles the per-source unseen-stair counts and $K = 8$ reranking evaluations supporting Section~\ref{sec:cohort_a_source} (Table~\ref{tab:app_sources}), the full multi-milestone orthogonal $2 \times 2$ protected-sidecar trajectories comparing \texttt{Pooled-n0} and arm-specific \texttt{vs\_zero} contrasts supporting Section~\ref{sec:short_retention} (Table~\ref{tab:app_milestones}), exact base-reward and causal-frame definitions, and the eight exploratory ablation studies (Table~\ref{tab:app_exploration}).}
\vspace{5pt}
\begin{center}
\refstepcounter{table}\label{tab:app_sources}
{\footnotesize TABLE~\thetable\\[-1pt]\scshape Autonomous completion by source and reranking budget\par}
\vspace{2.5pt}
\fontsize{8.05pt}{9.35pt}\selectfont
\setlength{\tabcolsep}{1.8pt}\renewcommand{\arraystretch}{0.98}
\begin{tabular*}{\linewidth}{@{\extracolsep{\fill}}lrccccccccrrcr@{}}
\toprule
Policy & $K$ & $s_{10}$ & $s_{11}$ & $s_{12}$ & $s_{13}$ & $s_{14}$ & $s_{15}$ & $s_{16}$ & $s_{17}$ & Count & $S$ (\%) & $\Delta S$ vs.\ base (pp) & $\Delta_K$ (pp) \\
\midrule
Struct-AWR & 1 & 54/54 & 57/54 & 59/62 & 50/56 & 64/62 & 54/57 & 59/60 & 56/63 & 921 & 89.94 & $+30.57$\, $[+21.19, +39.84]$ & --- \\
 & 8 & 48/58 & 59/59 & 60/60 & 56/57 & 61/52 & 61/59 & 54/62 & 58/62 & 926 & 90.43 & $+31.05$\, $[+21.88, +40.23]$ & $+0.49$ \\
\addlinespace[2.1pt]
Flat-AWR & 1 & 41/58 & 51/60 & 50/61 & 62/60 & 63/64 & 38/61 & 43/59 & 62/61 & 894 & 87.30 & $+27.93$\, $[+17.38, +38.48]$ & --- \\
 & 8 & 33/44 & 29/58 & 57/60 & 62/61 & 60/64 & 36/60 & 37/59 & 54/58 & 832 & 81.25 & $+21.88$\, $[+9.38, +34.18]$ & $-6.05$ \\
\addlinespace[2.1pt]
Flat-DPG & 1 & 57/58 & 49/53 & 60/62 & 63/55 & 50/37 & 19/61 & 60/61 & 42/59 & 846 & 82.62 & $+23.24$\, $[+12.21, +34.38]$ & --- \\
 & 8 & 46/58 & 50/49 & 64/63 & 63/52 & 53/30 & 21/56 & 62/59 & 22/59 & 807 & 78.81 & $+19.43$\, $[+7.52, +31.25]$ & $-3.81$ \\
\addlinespace[2.1pt]
Struct-DPG & 1 & 23/31 & 49/39 & 28/31 & 62/60 & 50/59 & 18/41 & 23/55 & 51/55 & 675 & 65.92 & $+6.54$\, $[-9.57, +22.46]$ & --- \\
 & 8 & 10/24 & 49/46 & 26/25 & 62/63 & 54/58 & 25/45 & 12/53 & 49/59 & 660 & 64.45 & $+5.08$\, $[-13.38, +23.64]$ & $-1.46$ \\
\bottomrule
\end{tabular*}
\par\vspace{2.2pt}\noindent\parbox{\linewidth}{\fontsize{7.65pt}{8.8pt}\selectfont\raggedright Each pair gives Offset/Transition completions, each out of 64. Learned arms have 1,024 trials each. The shared Frozen-Base completes 38 and 38 trials (76/128, 59.38\%). Brackets give paired 95\% intervals. The last column compares $K=8$ with $K=1$ within the same policy.}
\end{center}
\vspace{5pt}
\begin{center}
\refstepcounter{table}\label{tab:app_milestones}
{\footnotesize TABLE~\thetable\\[-1pt]\scshape Protected sidecars by baseline, support budget and factorial contrast\par}
\vspace{2.5pt}
\fontsize{8.05pt}{9.35pt}\selectfont
\setlength{\tabcolsep}{1.8pt}\renewcommand{\arraystretch}{0.98}
\begin{tabular*}{\linewidth}{@{\extracolsep{\fill}}lrrrccrc@{}}
\toprule
Arm & Own zero & \multicolumn{4}{c}{Change from pooled zero (pp)} & $H$ and $U$ (\%) & Change from own zero \\
\cmidrule(lr){3-6}
 & (\%) & 4 & 8 & 12, 95\% CI & 24, 95\% CI & $n=12$ & 12, pp and 95\% CI \\
\midrule
Target / Base & 56.35 & $+2.34$ & $+1.46$ & $+0.88$\, $[-3.32, +5.32]$ & $+1.46$\, $[-3.00, +6.08]$ & 63.38 / 5.08 & $+1.95$\, $[-2.64, +6.74]$ \\
Target / Hist & 57.62 & $-0.78$ & $+1.37$ & $+2.54$\, $[-1.71, +6.64]$ & $-0.20$\, $[-4.88, +4.32]$ & 65.14 / 5.18 & $+2.34$\, $[-2.15, +6.84]$ \\
Target / Cred & 58.20 & $+1.37$ & $+0.49$ & $+0.49$\, $[-3.20, +3.96]$ & $+1.17$\, $[-2.95, +5.08]$ & 64.16 / 6.25 & $-0.29$\, $[-5.66, +4.79]$ \\
Target / Hist+Cred & 57.52 & $+1.76$ & $+0.68$ & $-0.29$\, $[-4.61, +4.27]$ & $-1.66$\, $[-6.20, +2.66]$ & 63.57 / 6.45 & $-0.39$\, $[-5.08, +4.39]$ \\
\midrule
Prior / Base & 88.33 & $+0.56$ & $-1.34$ & $-0.61$\, $[-3.59, +2.44]$ & $-0.51$\, $[-3.02, +1.76]$ & 95.65 / 7.42 & $-0.10$\, $[-3.22, +3.13]$ \\
Prior / Hist & 89.50 & $-0.32$ & $+0.27$ & $-0.46$\, $[-3.13, +1.94]$ & $-0.61$\, $[-3.20, +2.32]$ & 95.85 / 7.47 & $-1.12$\, $[-4.20, +1.61]$ \\
Prior / Cred & 88.48 & $-0.02$ & $+0.17$ & $-1.25$\, $[-3.98, +1.49]$ & $-0.61$\, $[-3.82, +2.50]$ & 95.56 / 7.96 & $-0.88$\, $[-4.25, +2.59]$ \\
Prior / Hist+Cred & 89.06 & $+0.17$ & $+0.27$ & $-0.32$\, $[-2.91, +2.43]$ & $-1.39$\, $[-4.10, +1.27]$ & 95.61 / 7.08 & $-0.54$\, $[-3.66, +2.64]$ \\
\midrule
Target effect & Zero (pp) & 4 & 8 & 12, 95\% CI & 24, 95\% CI & $\Delta H$, $\Delta U$ (pp) & 12, DiD (pp), 95\% CI \\
History & $+0.29$ & $-1.37$ & $+0.05$ & $+0.44$\, $[-3.91, +4.49]$ & $-2.25$\, $[-6.25, +1.95]$ & $+0.59$ / $+0.15$ & $+0.15$\, $[-4.54, +4.88]$ \\
Credit & $+0.88$ & $+0.78$ & $-0.83$ & $-1.61$\, $[-5.42, +2.29]$ & $-0.88$\, $[-4.59, +2.73]$ & $-0.39$ / $+1.22$ & $-2.49$\, $[-7.32, +2.25]$ \\
Interaction & $-1.95$ & $+3.52$ & $+0.29$ & $-2.44$\, $[-9.57, +5.08]$ & $-1.17$\, $[-8.59, +6.35]$ & $-2.34$ / $+0.10$ & $-0.49$\, $[-9.77, +9.28]$ \\
\bottomrule
\end{tabular*}
\par\vspace{2.2pt}\noindent\parbox{\linewidth}{\fontsize{7.65pt}{8.8pt}\selectfont\raggedright Column headings 4--24 are support episodes. The pooled baseline is 57.42\% for target and 88.84\% for prior stairs. The last three rows report target contrasts. Their last column subtracts the corresponding zero-episode contrast. Interaction is the full difference in differences.}
\end{center}
\vspace{6pt}
}]

\textbf{Base $234\,$D Observation and Dense Per-Slot Reward:} Each $50\,$Hz observation concatenates base angular velocity ($3\,$D), projected gravity ($3\,$D), linear/yaw velocity command ($3\,$D, $c_{xy} = (0.35, 0.0)\,\mathrm{m/s}$, $c_z = 0$), $0.60\,$s sinusoidal gait clock ($2\,$D), encoder-offset joint position deviations ($12\,$D), joint velocity deviations ($12\,$D), previous base action ($12\,$D), and a $17 \times 11 = 187\,$D yaw-aligned height scan over $1.6\,\mathrm{m} \times 1.0\,\mathrm{m}$ at $0.10\,$m spacing. With body velocities $v, \omega$, horizontal gravity $g_{xy}$, base height $h$, clipped PD torque $\tau$, normalized action $a_t = \mathrm{clip}_{[-4,4]}((q_{\mathrm{exec},t} - q_{\mathrm{rest}})/0.25)$, and $12$-joint mean denoted by an overbar, the dense quality term $D_t$ in~\eqref{eq:base_reward_short} is
\begin{align}
D_t ={}& 1.5\,e^{-\|v_{xy} - c_{xy}\|^2 / 0.04} + 0.5\,e^{-(\omega_z - c_z)^2 / 0.04} \nonumber\\
&- \|g_{xy}\|^2 - 5(h - 0.32)^2 - 0.15\,v_z^2 - 0.04(\omega_x^2 + \omega_y^2) \nonumber\\
&- 0.005\|a_t - a_{t-1}\|^2 - 0.1\,\overline{(\tau / \tau_{\max})^2} - 0.0015\,\overline{|\tau \dot{q}|} \nonumber\\
&- 0.4\,\mathbf{1}_{c=0}\!\left(\|q - q_{\mathrm{rest}}\|^2 + v_x^2 + v_y^2\right).
\label{eq:base_reward_full}
\end{align}

\textbf{Causal Block History Frame ($83\,$D):} In Section~\ref{sec:short_retention}, each $25\,$Hz decision block logs
\begin{equation}
\begin{aligned}
f_b = \Big[&\tilde{p}_b^{(47)},\; \frac{u_{b-1}}{\bm{\rho}},\; \mathrm{clip}_{4}\!\left(\frac{q_{\mathrm{prevTgt}} - q_{\mathrm{meas}}}{\bm{\rho}}\right), \\
&\mathrm{clip}_{4}\!\left(\frac{q_{\mathrm{prevTgt}} - q_{\mathrm{teach}} - u_{b-1}}{\bm{\rho}}\right)\Big] \in \R^{83},
\end{aligned}
\label{eq:hist_frame}
\end{equation}
where $\tilde{p}_b^{(47)}$ is the normalized $47\,$D proprioceptive, command, and clock slice; a $15$-block ring buffer produces the $250\,$D summary $h_b = [\mu_7, \mu_{15}, \mu_7 - \mu_{15}, c_b]$ with fill fraction $c_b = \mathrm{count}/15$.

\textbf{Hypothesis-Indexed Cohort A Exploratory Studies (H1--H8):} Prior to the final protected-sidecar design, eight exploratory studies on the same benchmark established boundary conditions summarized in Table~\ref{tab:app_exploration}. All $95\%$ intervals use $B = 10{,}000$ two-way stratified paired cluster bootstrap draws resampling four sources inside each original four-source training stratum jointly with shared query columns; two-sided $80\%$-power minimum detectable effects use $\mde \approx 1.429\,\mathrm{HW}_{95}$.

\twocolumn[{%
\begin{center}
\refstepcounter{table}\label{tab:app_exploration}
{\footnotesize TABLE~\thetable\\[-1pt]\scshape Eight exploratory tests of adaptation and retention\par}
\vspace{2.5pt}
\fontsize{8.15pt}{9.45pt}\selectfont
\setlength{\tabcolsep}{2.8pt}\renewcommand{\arraystretch}{1.03}
\begin{tabular*}{\linewidth}{@{\extracolsep{\fill}}>{\raggedright\arraybackslash}p{0.037\linewidth}>{\raggedright\arraybackslash}p{0.145\linewidth}>{\raggedright\arraybackslash}p{0.139\linewidth}>{\raggedright\arraybackslash}p{0.337\linewidth}>{\raggedright\arraybackslash}p{0.283\linewidth}@{}}
\toprule
ID & Intervention & Evaluation & Paired changes in $S$ (pp) & Interpretation and limits \\
\midrule
H1 & Dense online AWR & 16 target and 16 continuation streams & At episode 12 versus the same arm at zero, $-1.17$\, $[-8.89, +6.74]$. & Against prior continuation controls, the two contrasts are $+10.64$\, $[+2.83, +19.43]$ and $+12.99$\, $[+3.91, +22.95]$. \\
\addlinespace[2.1pt]
H2 & Train for 1,000 episodes & 16 streams per update rate & Target, dense $-2.54$\, $[-11.23, +5.86]$, low clock $-9.96$\, $[-17.29, -2.34]$. & Prior, dense $-21.92$, low clock $-27.59$. Observed changes ranged from $-13.87$ to $-34.57$ pp. \\
\addlinespace[2.1pt]
H3 & Slow actor, source anchor or head only & 80 streams at 12 and 24 episodes & At 12, target DiD vs.\ dense was $-5.66$ for Slow, $-1.56$ for Anchor and $+3.32$\, $[-8.11, +14.26]$ for head only. Head-only retention DiD $+13.04$\, $[+1.32, +23.00]$. & With dense head-only updates, changes from zero were $-4.83$ pp on prior stairs at 12 and $-11.43$ pp on Offset at 24. \\
\addlinespace[2.1pt]
H4 & Distill a ten-slot critic & Three groups of eight sources, 3,072 tests & Symmetric $-$ direct $+4.00$\, $[-1.17, +9.47]$. Asymmetric $-$ symmetric $-2.15$\, $[-7.03, +2.64]$. Asymmetric $-$ direct $+1.86$\, $[-3.81, +7.62]$. & All three contrasts use two executed slots. Each interval spans zero. \\
\addlinespace[2.1pt]
H5 & Pretrain a four-frame history encoder & 16 sources, 64 online streams & Source contrast $+3.03$\, $[-20.70, +23.24]$. Low clock at 24, Token-Pre $-$ Token-Random DiD $+14.55$ pp. & The $-10.55$ pp imbalance at zero inflates the DiD. Token-Pre ended at 50.78\% vs.\ 61.72\% for a separate low-clock control with full observations. \\
\addlinespace[2.1pt]
H6 & Collect in four parallel worlds & 32 parallel and 16 control streams & Target DiD at 24, main $+4.39$\, $[-8.79, +16.11]$, low clock $-10.64$\, $[-17.97, -3.91]$. & At the main rate, prior completion changed by $-22.51$ pp from zero. The low-clock control was historical. \\
\addlinespace[2.1pt]
H7 & Centered AWR with a task head & 64 main streams, 48 variants, 144 readouts & At 12, target DiD $-8.79$\, $[-22.27, +3.91]$ and retention DiD $-17.63$\, $[-23.34, -12.06]$. & Task-head reranking changed completion by $-0.59$ pp versus twin-Q top-1. \\
\addlinespace[2.1pt]
H8 & Eight-point value gradient & 64 streams, 32 per contrast & Versus AWR at 12, target DiD $-4.30$\, $[-12.99, +5.57]$ and retention DiD $-8.11$\, $[-18.51, +0.39]$. & The critic preferred its own first block in 128/128 probes. Completion changed by $-2.54$ pp (Default) and $+1.56$ pp (Alternate). \\
\bottomrule
\end{tabular*}
\par\vspace{2.2pt}\noindent\parbox{\linewidth}{\fontsize{7.65pt}{8.8pt}\selectfont\raggedright DiD compares changes from each arm at zero episodes. Brackets give paired 95\% intervals. Budgets count support episodes.}
\end{center}
\vspace{8pt}
}]

\enlargethispage{-6.4\baselineskip}
\textbf{Per-Study Stratified Paired Cluster Bootstrap Protocol:} Every $95\%$ and $97.5\%$ confidence interval across Cohorts~A and~B draws $B = 10{,}000$ paired two-way cluster bootstrap replicates resampling training sources and held-out stair geometries simultaneously:
\begin{itemize}[leftmargin=*,itemsep=1.5pt]
\item \textbf{Cohort~A Source, Direct, and Studies H1--H7 (seed $903205$):} Source $2 \times 2$, Direct $E = 5$, and H4 execute one rollout per cell, resampling four sources inside each four-source stratum alongside $64$ holdout (or $32$ validation) columns per stair family and aligning shared \texttt{Frozen-Base} / \texttt{Frozen-Preview} to resampled columns.
\item \textbf{Cohort~A Study H8 (seed $903206$) and \texttt{Full-Distill} (seed $903207$):} Study H8 averages two repeats per cell on a single roster and shares one $32$-column draw across arms; \texttt{Full-Distill} averages two equally weighted rosters sharing the resampled training sources while drawing independent $32$-column samples per roster.
\item \textbf{Cohort~A Handover Stage~\texttt{E} Counterfactual Branching and $8$-Fold LOGO (seed $903218$):} Both handover-stage~\texttt{E} counterfactual branching (\texttt{matched}, \texttt{swapped}, and \texttt{gap}) and $8$-fold LOGO resample four sources per stratum and eight geometries simultaneously under seed $903218$, averaging four permuted parallel world-row layouts with equal tie splitting (exploratory intervals due to overlapping out-of-fold splits).
\item \textbf{Cohort~A Protection Ladder ($903208$) and Protected-Sidecar $2 \times 2$ ($903209$):} Averages two query repeats per cell first ($512$ own-domain, $512$ cross-domain, $1{,}024$ retention unique positions), then resamples four sources per stratum jointly with $32$ shared query columns. Two-sided $80\%$-power minimum detectable effects use $\mde = (z_{0.975} + z_{0.80})\,\mathrm{HW}_{95} / 1.96 \approx 1.429\,\mathrm{HW}_{95}$.
\item \textbf{Cohort~B Sixteen-Source and Matched Eight-Source Protocols:} Resamples $16$ (or $8$) independent training sources simultaneously with $64$ held-out stair geometries (averaging \texttt{Entry~0} and \texttt{Entry~1} within each geometry), verified against $32$ coarser posterior clusters in Appendix~\ref{app:entry_sat}. Family-wise error on the two prespecified sixteen-source confirmatory endpoints (\texttt{P1}, \texttt{P2}) is controlled via Bonferroni $97.5\%$ intervals ($\alpha / 2 = 0.025$).
\end{itemize}

\renewcommand{\thetable}{B.\Roman{table}}
\setcounter{table}{0}
\providecommand{\theHtable}{}
\renewcommand{\theHtable}{B.\arabic{table}}

\twocolumn[{%
\section{Cohort B Sixteen-Source Stationary and Switching Ledgers}
\label{app:cohort_b}
\vspace{1.5pt}
{\small This appendix provides the complete sixteen-source per-domain $(H, U, S)$ stationary ledger across all seven domains (Table~\ref{tab:app_stationary}, supporting Section~\ref{sec:confirmatory}) and the complete $20$-node bidirectional non-stationary switching ledger across Forward (\texttt{F}), Reverse (\texttt{R}), and stationary controls (\texttt{S\_heavy}, \texttt{S\_ice}) alongside the development grid selection results (Tables~\ref{tab:app_switching} and~\ref{tab:app_grid_sel}, supporting Section~\ref{sec:switching}).}
\vspace{3.0pt}
\begin{center}
\refstepcounter{table}\label{tab:app_stationary}
{\footnotesize TABLE~\thetable\\[-1pt]\scshape Stationary completion $S$ and event components $(H/U)$ in percent for 16 sources\par}
\vspace{2.5pt}
\fontsize{8.0pt}{9.30pt}\selectfont
\setlength{\tabcolsep}{1.85pt}\renewcommand{\arraystretch}{0.98}
\begin{tabular*}{\linewidth}{@{\extracolsep{\fill}}lrrrrrr@{}}
\toprule
Policy & Nominal & Offset load & Low friction & Heavy load & Icy stairs & Compound \\
\midrule
S1 & 97.41\, (99.71 / 2.29) & 54.98\, (59.18 / 4.20) & 83.74\, (92.04 / 8.30) & 19.73\, (22.46 / 2.73) & 25.39\, (28.81 / 3.42) & 4.20\, (4.35 / 0.15) \\
S2 & 96.63\, (99.37 / 2.73) & 63.09\, (67.33 / 4.25) & 80.91\, (90.82 / 9.91) & 22.61\, (26.22 / 3.61) & 28.37\, (31.69 / 3.32) & 6.74\, (7.18 / 0.44) \\
S4-T0 & 96.73\, (99.46 / 2.73) & 62.11\, (66.21 / 4.10) & 83.79\, (91.65 / 7.86) & 23.14\, (26.46 / 3.32) & 29.54\, (33.30 / 3.76) & 8.35\, (8.89 / 0.54) \\
\addlinespace[2.1pt]
S4-T1-Intra & 96.83\, (99.41 / 2.59) & 63.23\, (66.80 / 3.56) & 82.52\, (91.26 / 8.74) & 24.27\, (28.32 / 4.05) & 29.44\, (33.69 / 4.25) & 7.71\, (8.50 / 0.78) \\
Cross12 & 97.51\, (99.27 / 1.76) & 62.60\, (66.50 / 3.91) & 83.54\, (91.89 / 8.35) & 23.34\, (26.71 / 3.37) & 29.74\, (33.84 / 4.10) & 8.15\, (8.89 / 0.73) \\
Cross24 & --- & 62.74\, (66.85 / 4.10) & 83.84\, (91.31 / 7.47) & 25.10\, (28.66 / 3.56) & 28.71\, (32.96 / 4.25) & 8.11\, (8.79 / 0.68) \\
T0-CrossMean12 & --- & 63.23\, (67.29 / 4.05) & 82.18\, (90.58 / 8.40) & 25.93\, (29.15 / 3.22) & 29.49\, (33.40 / 3.91) & 8.01\, (8.59 / 0.59) \\
\bottomrule
\end{tabular*}
\par\vspace{2.2pt}\noindent\parbox{\linewidth}{\fontsize{7.65pt}{8.8pt}\selectfont\raggedright Each cell uses 2,048 trials. All seven methods gave $S=H=U=0$ for weak motors. Dashes denote unavailable nominal tests. Cross12 carries the ice posterior into its nominal test. With a heavy posterior the nominal result was 93.21 (98.68 / 5.47).}
\end{center}
\vspace{2.0pt}
\begin{center}
\refstepcounter{table}\label{tab:app_switching}
{\footnotesize TABLE~\thetable\\[-1pt]\scshape Switching queries and stationary controls for 16 sources\par}
\vspace{2.5pt}
\fontsize{8pt}{9.30pt}\selectfont
\setlength{\tabcolsep}{1.8pt}\renewcommand{\arraystretch}{0.96}
\begin{tabular*}{\linewidth}{@{\extracolsep{\fill}}lrlrrrrrrrrrrrc@{}}
\toprule
 &  &  & \multicolumn{4}{c}{Raw $z$-RMSE} & \multicolumn{2}{c}{Control RMSE} & \multicolumn{4}{c}{Completion (\%)} & \multicolumn{2}{c}{RW $-$ Cross (pp)} \\
\cmidrule(lr){4-7}\cmidrule(lr){8-9}\cmidrule(lr){10-13}\cmidrule(lr){14-15}
Order & Ep. & Regime & Cross & Scalar & RW & T0 & Cross & RW & Cross & Scalar & RW & T0 & $\Delta S$ & 95\% CI \\
\midrule
F & 9 & DryHigh & 0.903 & 0.299 & \textbf{0.269} & 0.171 & 0.856 & 0.269 & 93.16 & 95.12 & 95.51 & 95.65 & $+2.34$ & $[+0.00, +5.03]$ \\
F & 10 & DryHigh & 0.837 & 0.293 & \textbf{0.271} & 0.171 & 0.814 & 0.271 & 94.24 & 95.61 & 95.26 & 95.65 & $+1.03$ & $[-1.32, +3.76]$ \\
F & 12 & DryHigh & 0.739 & 0.296 & \textbf{0.271} & 0.172 & 0.735 & 0.270 & 94.29 & 94.63 & 96.24 & 95.07 & $+1.95$ & $[-0.05, +4.20]$ \\
F & 16 & DryHigh & 0.620 & 0.294 & \textbf{0.269} & 0.171 & 0.620 & 0.269 & 94.92 & 94.97 & 95.80 & 94.87 & $+0.88$ & $[-1.32, +3.22]$ \\
\addlinespace[2.1pt]
F & 17 & Ice & 0.831 & \textbf{0.570} & 0.580 & 0.656 & 0.831 & 0.575 & 32.81 & 30.03 & 30.22 & 30.57 & $-2.59$ & $[-6.64, +1.42]$ \\
F & 18 & Ice & 0.810 & \textbf{0.563} & 0.575 & 0.658 & 0.810 & 0.569 & 31.30 & 30.18 & 30.47 & 30.86 & $-0.83$ & $[-5.03, +3.47]$ \\
F & 20 & Ice & 0.774 & \textbf{0.566} & 0.575 & 0.656 & 0.774 & 0.569 & 29.39 & 28.52 & 30.66 & 32.18 & $+1.27$ & $[-3.17, +5.81]$ \\
F & 24 & Ice & 0.723 & \textbf{0.566} & 0.580 & 0.658 & 0.723 & 0.575 & 31.64 & 31.15 & 28.81 & 30.42 & $-2.83$ & $[-7.57, +2.05]$ \\
\midrule
R & 9 & DryHigh & 0.440 & 0.296 & \textbf{0.270} & 0.171 & 0.440 & 0.270 & 95.41 & 94.58 & 94.63 & 95.02 & $-0.78$ & $[-3.13, +1.42]$ \\
R & 10 & DryHigh & 0.431 & 0.297 & \textbf{0.270} & 0.171 & 0.431 & 0.270 & 95.26 & 94.78 & 95.46 & 94.97 & $+0.20$ & $[-1.76, +2.05]$ \\
R & 12 & DryHigh & 0.417 & 0.293 & \textbf{0.271} & 0.171 & 0.417 & 0.270 & 95.61 & 95.36 & 95.17 & 95.36 & $-0.44$ & $[-2.69, +1.71]$ \\
R & 16 & DryHigh & 0.397 & 0.295 & \textbf{0.270} & 0.172 & 0.397 & 0.270 & 95.61 & 95.51 & 95.75 & 95.70 & $+0.15$ & $[-1.76, +2.00]$ \\
\addlinespace[2.1pt]
R & 17 & Heavy & 1.593 & 0.803 & \textbf{0.754} & 0.589 & 1.593 & 0.914 & 25.15 & 24.76 & 25.05 & 23.97 & $-0.10$ & $[-4.15, +3.96]$ \\
R & 18 & Heavy & 1.550 & 0.785 & \textbf{0.748} & 0.590 & 1.550 & 0.910 & 23.63 & 23.68 & 25.24 & 24.02 & $+1.61$ & $[-2.59, +5.76]$ \\
R & 20 & Heavy & 1.476 & 0.796 & \textbf{0.750} & 0.586 & 1.476 & 0.911 & 24.27 & 24.32 & 23.49 & 25.00 & $-0.78$ & $[-4.98, +3.27]$ \\
R & 24 & Heavy & 1.364 & 0.808 & \textbf{0.751} & 0.590 & 1.364 & 0.912 & 24.61 & 25.24 & 23.93 & 24.90 & $-0.68$ & $[-4.20, +2.88]$ \\
\midrule
Static & 12 & Heavy & 0.816 & 0.802 & \textbf{0.753} & 0.589 & 0.919 & 0.912 & 24.17 & 23.83 & 24.12 & 24.66 & $-0.05$ & $[-4.00, +3.96]$ \\
Static & 24 & Heavy & 0.816 & 0.801 & \textbf{0.755} & 0.588 & 0.918 & 0.914 & 23.97 & 24.46 & 25.63 & 24.46 & $+1.66$ & $[-1.86, +5.13]$ \\
\addlinespace[2.1pt]
Static & 12 & Ice & \textbf{0.525} & 0.567 & 0.576 & 0.656 & 0.525 & 0.570 & 30.22 & 29.44 & 30.81 & 31.49 & $+0.59$ & $[-3.22, +4.54]$ \\
Static & 24 & Ice & \textbf{0.525} & 0.567 & 0.575 & 0.655 & 0.525 & 0.570 & 30.62 & 29.69 & 29.83 & 31.10 & $-0.78$ & $[-4.74, +3.17]$ \\
\bottomrule
\end{tabular*}
\par\vspace{2.2pt}\noindent\parbox{\linewidth}{\fontsize{7.65pt}{8.8pt}\selectfont\raggedright Bold marks the lowest raw $z$-RMSE among Cross, Scalar and RW in each row. T0 uses no cross-episode memory. Control RMSE uses projected coordinates. Paired intervals resample 16 sources and 64 geometries.}
\end{center}
\vspace{3.0pt}
}]

\textbf{Development Grid Selection for Process Noise ($q^*$) and Forgetting ($\lambda^*$):} Prior to locking the sixteen-source evaluation in Table~\ref{tab:app_switching}, candidate process-noise levels $q \in \{10^{-6}, 10^{-5}, 10^{-4}, 10^{-3}\}$ for \texttt{S4-T1-RW} and scalar forgetting factors $\lambda \in \{0.990, 0.995, 0.998\}$ for \texttt{S4-T1-Scalar} were swept on an independent development split (Table~\ref{tab:app_grid_sel}; $3.53$--$3.54\times 10^6$ valid blocks per grid point). Across the grid, \texttt{S4-T1-RW} achieved aggregate raw $z$-RMSE of $0.5719$ ($q = 10^{-6}$), $0.5217$ ($q = 10^{-5}$), $\mathbf{0.5024}$ ($q^* = 0.0001$), and $0.5115$ ($q = 10^{-3}$), while \texttt{S4-T1-Scalar} achieved $\mathbf{0.5331}$ ($\lambda^* = 0.990$), $0.5478$ ($\lambda = 0.995$), and $0.5877$ ($\lambda = 0.998$). Both selected hyperparameters ($q^* = 0.0001$, $\lambda^* = 0.990$) were frozen before query evaluation.

\textbf{Numerical Stability and Stationary Overhead:} Zero linear-algebra solve errors occurred across all $20$ switching and stationary nodes. On \texttt{S\_heavy}, adding eigendecomposed process noise $q^* = 0.0001$ improves stationary estimation accuracy relative to pure accumulation ($0.755$ vs.\ $0.816$), whereas on \texttt{S\_ice} it incurs a modest $0.050$ raw-RMSE trade-off ($0.575$ vs.\ $0.525$) while avoiding precision lockup when leaving heavy payloads.

\vspace{6pt}
\begin{center}
\refstepcounter{table}\label{tab:app_grid_sel}
{\footnotesize TABLE~\thetable\\[-1pt]\scshape Filter settings on the development split\par}
\vspace{2.5pt}
\fontsize{8.05pt}{9.35pt}\selectfont
\setlength{\tabcolsep}{1.9pt}\renewcommand{\arraystretch}{0.97}
\begin{tabular*}{\linewidth}{@{\extracolsep{\fill}}llrrc@{}}
\toprule
Filter & Parameter & Valid blocks & Raw RMSE & Selection \\
\midrule
RW & $q=0.000001$ & 3,532,705 & 0.5719 &  \\
RW & $q=0.00001$ & 3,535,050 & 0.5217 &  \\
RW & $q=0.0001$ & 3,535,276 & \textbf{0.5024} & Selected \\
RW & $q=0.001$ & 3,539,814 & 0.5115 &  \\
\midrule
Scalar & $\lambda=0.990$ & 3,542,015 & \textbf{0.5331} & Selected \\
Scalar & $\lambda=0.995$ & 3,543,211 & 0.5478 &  \\
Scalar & $\lambda=0.998$ & 3,537,638 & 0.5877 &  \\
\bottomrule
\end{tabular*}
\end{center}
%

\renewcommand{\thetable}{C.\Roman{table}}
\setcounter{table}{0}
\providecommand{\theHtable}{}
\renewcommand{\theHtable}{C.\arabic{table}}

\twocolumn[{%
\section{Entrance Asymmetry, Flat-Approach Saturation, and Cluster Sensitivity}
\label{app:entry_sat}
\vspace{2pt}
{\small This appendix documents two physical mechanisms underlying Cohort~B (entrance-side asymmetry between the two balanced query entrances and rapid flat-approach observability saturation prior to first-riser contact; Fig.~\ref{fig:app_entry_sat}) and verifies statistical invariance when tightening the geometry-cluster bootstrap from $64$ geometries to $32$ coarser posterior clusters (Table~\ref{tab:app_clusters}).}
\vspace{6pt}
\begin{center}
\refstepcounter{figure}\label{fig:app_entry_sat}
\includegraphics[width=\textwidth]{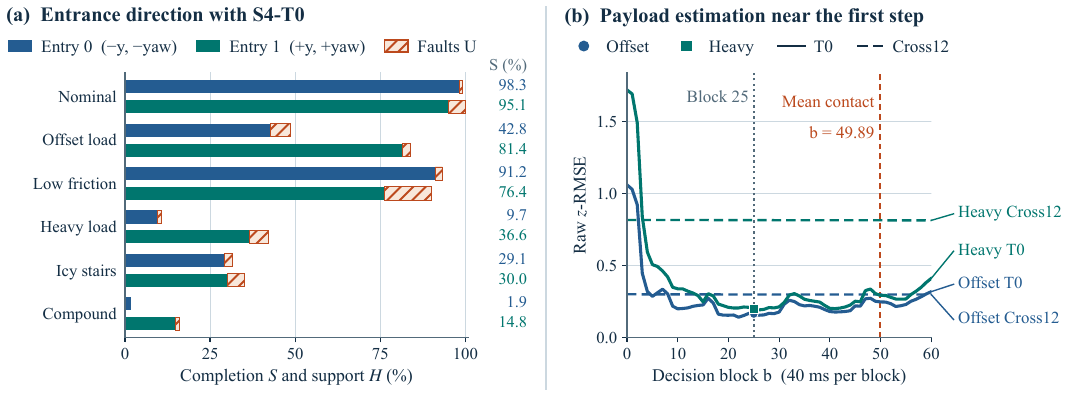}
\par\vspace{3pt}
\parbox{\textwidth}{\footnotesize Fig.~\thefigure. Physical diagnostics across 16 sources. (a) Each entrance has $1{,}024$ trials per domain. The two entrances jointly reverse lateral displacement and yaw. Solid bars show strict completion $S$ and hatched extensions show post-support faults $U$, giving total support $H=S+U$. Both entrances have zero support under weak motor gain. (b) Four-dimensional raw $z$-RMSE over blocks 0--60. At block 25, \texttt{S4-T0} reaches $0.162$ on the offset load and $0.198$ on the heavy load. The line at $b=49.89$ marks mean first-riser contact. Individual contact times vary.}
\end{center}
\vspace{8pt}
}]

\textbf{Sign-Balanced Entrance Asymmetry:} Every Cohort~B query geometry is evaluated from two sign-balanced initial poses (\texttt{Entry~0} with negative lateral offset and yaw versus \texttt{Entry~1} with positive lateral offset and yaw, magnitudes sampled independently). As shown in Fig.~\ref{fig:app_entry_sat}(a), although \texttt{Nominal-All} stays balanced ($98.3\%$ vs.\ $95.1\%$), eccentric lateral torso loads induce substantial directional asymmetry on \texttt{A\_ood}, \texttt{A\_heavy32}, and \texttt{AB\_compound} because the fixed lateral payload moment either aligns with or opposes the robot's initial yaw correction into riser~1. Averaging across both sign-balanced entrances prevents one-sided entry bias from inflating reported shift robustness.

\textbf{Flat-Approach Observability Saturation and Dry-Start Ice Unobservability:} Fig.~\ref{fig:app_entry_sat}(b) plots four-dimensional raw $z$-RMSE across decision blocks $b=0$--$60$, spanning the $2.0\,$m dry approach and the mean first-riser contact at $b=49.89$. Starting from initial estimation error above $1.0$ (\texttt{A\_ood}) and $1.7$ (\texttt{A\_heavy32}), \texttt{S4-T0} drives payload-shift raw $z$-RMSE down to $0.162$--$0.198$ by block $b = 25$ ($1.0\,$s into flat walking), whereas carrying a stationary cross-episode posterior (\texttt{Cross12}) starts flat at $0.30$ (\texttt{A\_ood}) or $0.82$ (\texttt{A\_heavy32}) with minimal pre-contact drift. In \texttt{B\_stair\_ice}, however, the flat approach itself has dry high friction ($\mu_{\mathrm{start}} = 1.0$) while only the risers and landing are icy ($\mu_{\mathrm{step}} = 0.18$, used as diagnostic $e_4$), so untouched stair ice is physically unobservable before contact (dry-ground contact naturally shifts axis-$4$ discrepancy relative to the icy stair label from $0.861$ to $1.092$). Carrying an icy versus dry prior therefore shifts pre-riser commands minimally ($1.929\mrad$ requested residual, $4.809\mrad$ motor target; \texttt{M3} $= -0.83\pp$).

\textbf{Posterior-Cluster Bootstrap Sensitivity ($64$ vs.\ $32$ Clusters):} To verify that shared support-stream assignments across adjacent geometry columns do not artificially narrow confidence intervals, we recomputed every contrast under its original source count ($16$ sources for \texttt{O1} and all $60$ stationary $(H, U, S)$ contrasts; $8$ sources for the remaining seven probe and online-adaptation rows in Table~\ref{tab:app_clusters}) after coarsening the $64$ geometries into $32$ clusters formed by pairing adjacent geometry columns sharing support-stream assignments rather than clustering by stair-geometry similarity: $0/60$ stationary contrasts flipped zero-coverage status, and all $8/8$ rows in Table~\ref{tab:app_clusters} likewise show $0/8$ flips (outside the table, isolated boundary contrasts touching zero shift marginally, such as post-ice nominal \texttt{S1-T2} $-$ \texttt{T2-Frozen} from $[-8.30, +0.00]$ to $[-8.30, -0.10]$).

\begin{center}
\refstepcounter{table}\label{tab:app_clusters}
{\footnotesize TABLE~\thetable\\[-1pt]\scshape Paired 95\% intervals by geometry grouping\par}
\vspace{2.5pt}
\fontsize{8pt}{9.30pt}\selectfont
\setlength{\tabcolsep}{1.7pt}\renewcommand{\arraystretch}{1}
\begin{tabular*}{\linewidth}{@{\extracolsep{\fill}}lrrrr@{}}
\toprule
Contrast & Src. & pp & 64 groups & 32 groups \\
\midrule
O1, III & 16 & $+0.39$ & $[-1.23, +2.01]$ & $[-1.17, +1.98]$ \\
O2, III & 8 & $+2.91$ & $[+0.24, +6.10]$ & $[+0.17, +6.15]$ \\
O3, weak & 8 & $+5.08$ & $[+1.27, +9.18]$ & $[+1.37, +8.98]$ \\
\addlinespace[2.1pt]
M4, III & 8 & $-0.59$ & $[-6.45, +5.37]$ & $[-6.37, +5.25]$ \\
M4, AB & 8 & $+5.96$ & $[+0.39, +12.70]$ & $[+0.39, +12.50]$ \\
\addlinespace[2.1pt]
Full, BWT & 8 & $-10.79$ & $[-17.53, -5.27]$ & $[-17.53, -5.27]$ \\
Anchor, nom. & 8 & $+9.69$ & $[+6.62, +12.79]$ & $[+6.74, +12.65]$ \\
Anchor, III & 8 & $-6.47$ & $[-11.21, -2.08]$ & $[-11.16, -2.10]$ \\
\bottomrule
\end{tabular*}
\par\vspace{2.2pt}\noindent\parbox{\linewidth}{\fontsize{7.65pt}{8.8pt}\selectfont\raggedright O1 compares ungated with Cross, O2 grid with S2, and O3 post- with pre-guard lead. M4 compares Full with Frozen at 100 episodes. AB is exploratory. At 200 episodes, BWT uses S4-T0 and Anchor uses FixCredit. Group counts refer to geometries.}
\end{center}
%

\renewcommand{\thetable}{D.\Roman{table}}
\setcounter{table}{0}
\providecommand{\theHtable}{}
\renewcommand{\theHtable}{D.\arabic{table}}

\twocolumn[{%
\section{Online Adaptation Trajectories, Update-Clock Closure, and Hyperparameters}
\label{app:t2_clocks}
\vspace{1.0pt}
{\small This appendix reports complete five-milestone trajectories across all seven Cohort~B online adaptation arms (Table~\ref{tab:app_t2_full}, supporting Section~\ref{sec:t2_online}), exact update-clock telemetry confirming algebraic closure across all three repair steps (Table~\ref{tab:app_clocks}), and the unified Cohort~A and Cohort~B architectural hyperparameter contract.}
\vspace{2.5pt}
\begin{center}
\refstepcounter{table}\label{tab:app_t2_full}
{\footnotesize TABLE~\thetable\\[-1pt]\scshape Completion (\%) by support episode and test domain for eight matched sources\par}
\vspace{2.5pt}
\fontsize{8.25pt}{9.55pt}\selectfont
\setlength{\tabcolsep}{2.6pt}\renewcommand{\arraystretch}{0.98}
\begin{tabular*}{\linewidth}{@{\extracolsep{\fill}}lrrrrrrrrrrr@{}}
\toprule
 & \multicolumn{5}{c}{Suite III} & \multicolumn{2}{c}{Compound} & \multicolumn{2}{c}{Heavy and ice} & \multicolumn{2}{c}{Reset nominal} \\
\cmidrule(lr){2-6}\cmidrule(lr){7-8}\cmidrule(lr){9-10}\cmidrule(lr){11-12}
Arm & 12 & 24 & 50 & 100 & 200 & 100 & 200 & Heavy, 200 & Ice, 200 & 100 & 200 \\
\midrule
T2-Frozen & 15.53 & 15.55 & 14.94 & 16.14 & 15.01 & 7.23 & 6.54 & 19.53 & 33.98 & 97.73 & 97.46 \\
T2-LatentRL & 13.89 & 13.50 & 14.53 & 13.62 & 14.45 & 4.69 & 5.18 & 21.97 & 30.66 & 97.44 & 97.14 \\
S1-T2 & 9.81 & 7.52 & 10.03 & 13.55 & 12.45 & 7.91 & 8.79 & 16.89 & 24.12 & 91.53 & 90.19 \\
\addlinespace[2.1pt]
T2-Full & 11.72 & 11.91 & 13.82 & 15.55 & 16.63 & 13.18 & 10.84 & 19.04 & 36.62 & 90.75 & 87.16 \\
T2-FixCredit & 10.45 & 11.30 & 13.11 & 13.48 & 13.40 & 3.71 & 8.40 & 22.75 & 22.46 & 91.26 & 88.31 \\
T2-FixAnchor & 14.60 & 13.53 & 14.18 & 13.65 & 6.93 & 6.54 & 1.27 & 14.06 & 12.40 & 97.53 & 98.00 \\
T2-FixWarm & 13.92 & 13.75 & 13.65 & 13.55 & 7.89 & 6.93 & 2.25 & 17.19 & 12.11 & 98.00 & 98.49 \\
\bottomrule
\end{tabular*}
\par\vspace{2.2pt}\noindent\parbox{\linewidth}{\fontsize{7.65pt}{8.8pt}\selectfont\raggedright Suite III averages heavy load, icy stairs, weak motors and the compound shift equally. Weak-motor completion was 0.00\% for every arm at every checkpoint.}
\end{center}
\vspace{2.5pt}
\begin{center}
\refstepcounter{table}\label{tab:app_clocks}
{\footnotesize TABLE~\thetable\\[-1pt]\scshape Update counts by interval and cumulative training steps\par}
\vspace{2.5pt}
\fontsize{8.05pt}{9.35pt}\selectfont
\setlength{\tabcolsep}{2pt}\renewcommand{\arraystretch}{0.93}
\begin{tabular*}{\linewidth}{@{\extracolsep{\fill}}lrrrrrrrr@{}}
\toprule
 &  & \multicolumn{2}{c}{Since preceding log} & \multicolumn{3}{c}{Cumulative counts} & \multicolumn{2}{c}{Arm totals} \\
\cmidrule(lr){3-4}\cmidrule(lr){5-7}\cmidrule(lr){8-9}
Arm & Episodes & Valid ID & One-slot faults & TD blocks & Critic steps & Actor steps & Prefix & One-slot faults \\
\midrule
T2-FixCredit & 5--12 & 100,644 & 68 & 149,326 & 201,424 & 100,328 & 48,614 & 1,181 \\
 & 51--100 & 687,952 & 302 & 1,347,323 & 2,597,418 & 1,298,325 &  &  \\
 & 151--200 & 708,428 & 223 & 2,751,910 & 5,406,592 & 2,702,912 &  &  \\
\addlinespace[2.1pt]
T2-FixAnchor & 5--12 & 100,930 & 60 & 149,889 & 201,980 & 100,606 & 48,899 & 1,217 \\
 & 51--100 & 681,328 & 295 & 1,325,840 & 2,553,882 & 1,276,557 &  &  \\
 & 151--200 & 699,406 & 258 & 2,717,258 & 5,336,718 & 2,667,975 &  &  \\
\addlinespace[2.1pt]
T2-FixWarm & 5--12 & 97,607 & 67 & 147,167 & 195,348 & 81,674 & 49,493 & 1,213 \\
 & 51--100 & 693,303 & 306 & 1,331,154 & 2,563,322 & 1,265,661 &  &  \\
 & 151--200 & 712,570 & 229 & 2,746,244 & 5,393,502 & 2,680,751 &  &  \\
\bottomrule
\end{tabular*}
\par\vspace{2.2pt}\noindent\parbox{\linewidth}{\fontsize{7.65pt}{8.8pt}\selectfont\raggedright Each arm spans 32 learners. The last two columns apply to the entire arm. The fault total sums all seven logged intervals, including the four omitted here. All linear solves succeeded.}
\end{center}
\vspace{2.5pt}
}]

\textbf{Update-Clock Algebraic Verification:} Across all milestones $n \in \{4, 12, 24, 50, 100, 150, 200\}$ of \texttt{T2-FixCredit}, \texttt{T2-FixAnchor}, and \texttt{T2-FixWarm}, critic updates satisfy exact algebraic closure $q_{\mathrm{steps}} = 2(\text{cumulative TD} - \text{prefix})$ (e.g., at $n = 200$ on \texttt{T2-FixAnchor}, $2 \times (2{,}717{,}258 - 48{,}899) = 5{,}336{,}718$), and single-slot absorbing blocks across all $32$ learners and seven milestones sum to $1{,}181$, $1{,}217$, and $1{,}213$ with zero solve errors.

\textbf{Unified Hyperparameter and Parameter-Count Contract:} Both cohorts share the $200\,$Hz MuJoCo-Warp plant, $50\,$Hz base policy, $C = 5, E = 2$ box $\bm{\rho} = \pm(120, 300, 300)\mrad$, slew $\bm{\Delta}_{\max} = (60, 150, 150)\mrad/\text{slot}$, and discount $\gamma_{\mathrm{slot}} = e^{-0.002}$ (\texttt{TD5} in source training and Cohort~A sidecars; one-block TD in Cohort~B \texttt{T2}).
\begin{itemize}[leftmargin=*,itemsep=0.6pt,topsep=1.5pt]
\item \textbf{Cohort~A Source and Protected Sidecar:} Source \texttt{Struct-AWR} trains over $4{,}096$ parallel worlds ($1{,}000$ twin-Q warmup steps, batch $2{,}048$, actor/critic learning rates $3 \times 10^{-5} / 3 \times 10^{-4}$, Polyak $\tau = 0.01$, reference dropout $0.1$, evaluated at $q = 8{,}192$). Protected-sidecar streams use batch $64$, $1$ critic step per $64$ slots, actor every $2$ critic steps, \texttt{warmup\_q = 24}, sidecar lr $3 \times 10^{-5}$, online anchor $\beta = 0.01$, and nominal distillation~\eqref{eq:lnom} ($16$ states, weight $0.01$), with \texttt{ActorHistorySidecar} ($11{,}299$ params; trunk frozen) and trainable twin critics plus \texttt{CriticHistorySidecar} ($24{,}512$ params/critic).
\item \textbf{Cohort~B Conditioning, Filtering, and Rank-$8$ LoRA:} Teacher \texttt{S2} trains $16$ seeds over $\mathcal{E}_{\mathrm{src}}$; student \texttt{S4-T0} trains its $15$-block ($250\,$D, $0.20$ previous-residual joint-mask dropout) encoder via $4$ closed-loop DAgger rounds around frozen \texttt{S2} (round~$0$ zeroes pre-jitter estimate; all four rounds inject $\sigma = 0.05$ micro-jitter before $\Tenv$; $16{,}384$ worlds/source, $640$ Adam updates/head over $2{,}621{,}440$ sampled blocks, $3{,}200$ head updates, $512$ dynamics-head updates, $129.88\,$M valid blocks across $16$ sources). Per source, \texttt{src\_calib} ($4{,}096$ worlds from mixed $\mathcal{E}_{\mathrm{src}}$) fits single $(W, \tau)$ and four-stratum $\delta_{\mathrm{gate}}$. Online $200$-episode \texttt{T2} schedules up to $8$ shared-replica worlds/learner and attaches rank-$8$ LoRA~\cite{hu2022lora} to \texttt{encoder.0.weight} and \texttt{heads.weight} ($5{,}456$ params in \texttt{S1-T2}; $5{,}460$ with $4\,$D $\Delta z$ in conditioned arms; $4$ in \texttt{T2-LatentRL}; $0$ in \texttt{T2-Frozen} with independent trajectory \texttt{T1} filtering), using warm-started \texttt{StructuralQ}, one-block TD, and $K = 8$ \texttt{Candidate-AWR}. Joint \texttt{FixAnchor} (\texttt{zero\_offset\_anchor = True} on $316\,$D-state [$234\,$D obs, $70\,$D preview, $12\,$D prev.\ residual] + $4\,$D-latent \texttt{StructuralActor}, \texttt{encoder.0} input $238\,$D) sets \texttt{distill = 0.25}, strips $\Delta z = \mathbf{0}$ on nominal anchor evaluation, and recomputes frozen teacher and LoRA student live in \texttt{float32} on even \texttt{src\_calib} batches ($50/50$ stored-$z$ vs.\ $z = \mathbf{0}$); \texttt{FixWarm} sets \texttt{warmup\_q = 1,000}.
\end{itemize}

\clearpage
\onecolumn
\begin{center}
\refstepcounter{figure}\label{fig:app_archive}
\includegraphics[width=\textwidth]{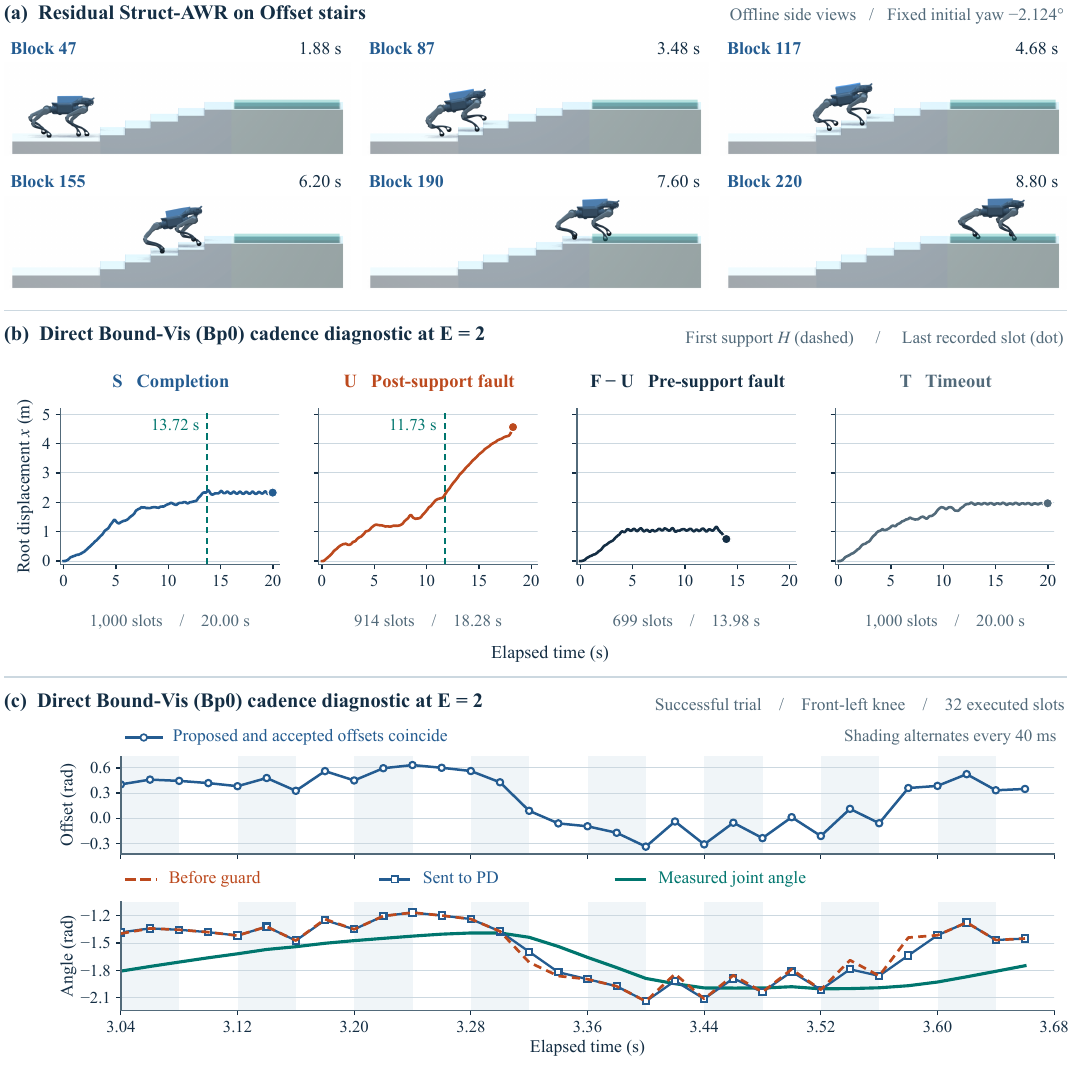}
\par\vspace{3pt}
\parbox{\textwidth}{\footnotesize Fig.~\thefigure. Locomotion and control signals from two experiments. (a) Six forward-kinematics renderings from a single Struct-AWR trial on Offset stairs. World translation and joint angles were recorded, roll and pitch were recovered from body-frame gravity, and yaw was held at the initial $-2.124^\circ$. The images supply no outcome labels. (b,c) These trials use Direct Bound-Vis (Bp0) at $C=5$, $E=2$ (25~Hz), distinct from the residual Struct-AWR in (a) and the $C=E=5$ Direct benchmark at 10~Hz in Fig.~\ref{fig:cohort_a_source}(b). (b) Logged events determine the four outcomes. Displacement is relative to each trial's first world $x$ coordinate. Dashed lines mark first support and the dots mark the last sampled slot. (c) A detail of the successful trial in (b). Bp0 adds the accepted offset to the rest angle. The lower traces distinguish the resulting target, the command after the outer guard and the measured angle. These traces illustrate signal timing only.}
\end{center}

\end{document}